\documentclass{article} 
\PassOptionsToPackage{table}{xcolor}
\usepackage{iclr2026_conference,times}

\usepackage{amsmath,amsfonts,bm}

\def\eqref#1{equation~\ref{#1}}

\def\1{\bm{1}}

\DeclareMathAlphabet{\mathsfit}{\encodingdefault}{\sfdefault}{m}{sl}
\SetMathAlphabet{\mathsfit}{bold}{\encodingdefault}{\sfdefault}{bx}{n}

\usepackage{hyperref}
\usepackage{url}
\usepackage{booktabs}
\usepackage{graphicx}
\usepackage{multirow}
\usepackage{amsmath,amssymb,amsthm}
\usepackage{xcolor}
\definecolor{rowhl}{RGB}{232,242,255}
\usepackage{float}
\usepackage{algorithm}
\usepackage{algorithmic}
\makeatletter
\renewcommand\paragraph{\@startsection{paragraph}{4}{\z@}{0.5ex plus 0.2ex minus 0.1ex}{-1em}{\normalfont\normalsize\bfseries}}
\makeatother
\usepackage{tcolorbox}
\tcbuselibrary{skins}
\newtcolorbox{promptbox}[1][]{
enhanced, colback=gray!5, colframe=gray!60, fonttitle=\bfseries\small, title=#1, boxrule=0.5pt, arc=2pt, left=6pt, right=6pt, top=4pt, bottom=4pt, fontupper=\small\ttfamily }

\title{One Model, Many Minds: Strategy-Diversified Reasoning Is a Cross-Model Ensemble in Disguise}

\author{Ning Liu \\
Independent Researcher \\
\texttt{ningliu@umich.edu} }

\usepackage{adjustbox}
\iclrpreprintcopy
\begin{document}

\maketitle

\begin{abstract}
The dominant recipe for test-time scaling is to \emph{sample more}: draw many reasoning chains from one model and aggregate them. Yet chains from the same model under the same prompt share the same failure modes, so their errors are correlated and accuracy saturates well before the compute budget does. Cross-model ensembles break this correlation, but at the price of running several large models. We ask whether that diversity is genuinely \emph{architectural}, or merely \emph{structural} and reproducible within a single model. By forcing one model through deliberately distinct reasoning strategies (algebraic, geometric, backward, inductive, analogical), we decorrelate its errors partway toward switching models, although the effect depends on the model: on Claude Sonnet 4.6, strategy diversification drops the mean pairwise error correlation from $0.69$ (temperature) to $0.60$, against $0.43$ for a five-model ensemble ($0.62$, $0.51$ and $0.46$ with a $30$K-token cap), without lowering per-attempt accuracy. The resulting single-model ensemble, \textbf{One Model, Many Minds (OMMM)}, is broadly comparable to self-consistency under majority voting, and with the same adjudication step applied to both it improves accuracy by $2.6$ points on $290$ competition-math problems, pooled over three models. The rate at which the strategies agree is also a free confidence signal for selective prediction. Our results suggest that, for some models, how \emph{differently} a model reasons matters more for decorrelating its errors than how \emph{many} times it answers.
\end{abstract}

\section{Introduction}
\label{sec:intro}

Chain-of-thought (CoT) prompting made step-by-step reasoning the default interface to large language models~\citep{wei2022chain,kojima2022large}, and the prevailing way to spend \emph{more} test-time compute on it is to \emph{sample more}: draw many chains of thought and aggregate them, as in Self-Consistency~\citep{wang2023selfconsistency} and Best-of-$N$~\citep{lightman2023verify}. This treats each sample as an independent draw at the answer, so that coverage grows and the majority vote sharpens with scale~\citep{brown2024large,snell2025scaling}. But samples from \emph{one model} at \emph{one prompt} are not independent: sharing the same weights, data, and prompt, they tend to make the \emph{same mistakes}, since a model that misreads a problem geometrically misreads it the same way on resample. Self-consistency therefore saturates within a handful of samples~\citep{sprague2024cot}: ``diminishing returns'' names the symptom, while the cause is \emph{error correlation}.

Ensemble theory makes this precise for averaged predictions: the ambiguity decomposition~\citep{krogh1994ensemble} writes the squared error of an averaging ensemble as the average member error minus a diversity term that grows as members \emph{decorrelate}. An ensemble of identical predictors has zero diversity and no benefit, and decorrelated members are exactly what make deep ensembles~\citep{lakshminarayanan2017simple} and random forests~\citep{breiman2001random} work. This is also why \emph{cross-model} ensembles of language models help: different architectures, trained differently, have different failure modes, so aggregating or fusing them genuinely improves accuracy~\citep{jiang2023llmblender,wang2024mixtureofagents}. The catch is cost: a cross-model ensemble runs several large models, each with its own deployment.

\begin{figure}[t]
\centering
\includegraphics[width=\linewidth]{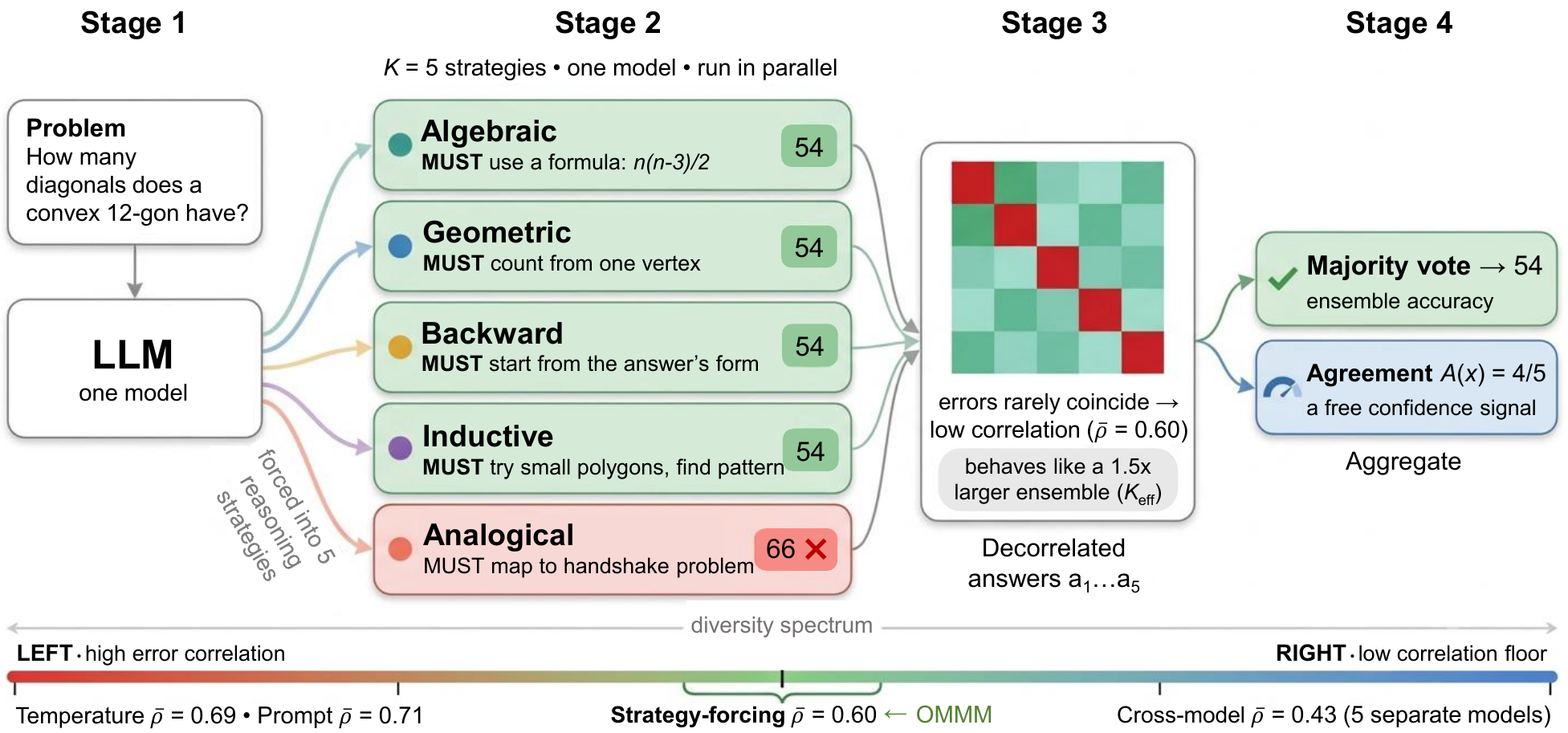}\vspace{-0.17in}
\caption{\textbf{One Model, Many Minds (OMMM).} A single model solves the same problem under $K$ reasoning strategies that invoke structurally different computations, each enforced by a system prompt with explicit \texttt{MUST}/\texttt{MUST NOT} constraints. Their errors are partly \emph{decorrelated} (an algebraic mistake and a geometric mistake arise from different computations), which raises the chance that some candidate is correct, and cross-strategy \emph{agreement} $A(x)$ doubles as a free confidence signal. The $K$ generations are independent and run in parallel, so the wall-clock cost is that of a single solution.}
\label{fig:method}
\vspace{-0.05in}
\end{figure}

We ask a simple question: \emph{is the decorrelation that cross-model ensembles buy actually about the models, or about the diversity of computation they induce?} If the latter, we should be able to induce the same decorrelation \emph{inside a single model}, by making it compute differently each time. The phrase ``a cross-model ensemble in disguise'' names this hypothesis, and our results support it only in part: strategy forcing recovers part of the cross-model decorrelation for some models but not for others, and does not reach it. Our lever is to force the model into structurally distinct \emph{reasoning strategies} (solving the problem algebraically, geometrically, backward, inductively, or by analogy), each enforced by a short system prompt with explicit \texttt{MUST}/\texttt{MUST NOT} constraints, echoing classical taxonomies of problem solving~\citep{polya1945how} and related to prior methods that diversify prompts, perspectives, or reasoning approaches~\citep{li2023diverse,naik2023diverse,zhang2024selfcontrast}, here with a predefined strategy set, explicit constraints, and no cross-perspective critique. An algebraic error and a geometric error arise from different computations, so we expect them to coincide less often than errors from repeated sampling, which is the kind of decorrelation an ensemble needs.

We call this \textbf{One Model, Many Minds (OMMM)} and study it through the lens of ensemble diversity. Our central experiment fixes a model and a problem set and measures pairwise error correlation $\rho$ under four diversity sources at a matched budget of five generations: temperature sampling, prompt rephrasing, strategy-forcing (ours), and a true cross-model ensemble. On Claude Sonnet 4.6 we find an ordering (Figure~\ref{fig:mechanism}): temperature and prompt variation leave errors strongly correlated, while strategy-forcing lowers correlation further, partway toward the cross-model reference; the size of this effect depends on the model. Because the strategies run independently and in parallel, OMMM's wall-clock cost is that of a single generation. Our core contributions are:
\begin{itemize}
    \itemsep0.15em
    \item We diagnose the bottleneck of test-time scaling by measuring how LLM error correlation depends on the \emph{source} of diversity: on Claude Sonnet 4.6, temperature ($\bar\rho{=}0.69$) and prompt ($0.71$) stay strongly correlated, strategy-forcing drops to $0.60$, and cross-model to $0.43$, an ordering consistent with self-consistency's saturation; with a $30$K-token cap it holds for Sonnet and Qwen3-235B but not DeepSeek-V3.2.
    \item We introduce \emph{strategy-forcing} and show the lever is structural: making one model compute differently decorrelates its errors \emph{without} lowering per-attempt accuracy, unlike a cross-model ensemble, which decorrelates only by admitting weaker models. On Claude Sonnet 4.6 strategy-forcing attains the highest answer coverage of the four sources.
    \item We convert this decorrelation into accuracy: OMMM's majority-vote accuracy is broadly comparable to self-consistency, and with the same adjudication applied to both, it improves pooled competition-math accuracy by $2.6$ points [$0.7$, $4.7$] at $1.03$--$1.28\times$ the tokens, using about half the tokens of multi-agent debate.
    \item We extract a free confidence signal from the same decorrelation: cross-strategy \emph{agreement} is a training-free, verifier-free signal whose calibration relative to self-consistency vote frequency is benchmark-dependent, and answering only when the strategies agree raises AIME accuracy on the answered subset from $37\%$ to $100\%$ (selective prediction).
\end{itemize}

\section{Related Work}
\label{sec:related}

\paragraph{Sampling-based test-time scaling.}
CoT~\citep{wei2022chain,kojima2022large} and problem-decomposition prompting~\citep{zhou2023leasttomost} elicit multi-step reasoning. Self-Consistency~\citep{wang2023selfconsistency} samples many such chains and majority-votes, while Best-of-$N$ and tree/graph search~\citep{yao2023tree,besta2024got} expand the space of constructed solutions. They all draw their diversity from a single source, \emph{temperature}: repeated samples of one model under one prompt. Scaling this repeated sampling reliably grows coverage~\citep{brown2024large} and can rival parameter scaling~\citep{snell2025scaling,muennighoff2025s1}, but the payoff from pure resampling is uneven and saturates~\citep{sprague2024cot}. We diagnose the saturation as \emph{error correlation} and show that the lever is changing the \emph{source} of diversity, whereas increasing the \emph{amount} yields little. Orthogonal to how candidates are sampled, test-time compute can also be spent on latent reasoning depth~\citep{liu2027scalinglaws} or on an agent's epistemic working memory for multi-hop reasoning~\citep{liu2026track}.

\paragraph{Diversity of prompts and perspectives.}
DiVeRSe~\citep{li2023diverse} and diversity-of-thought prompting~\citep{naik2023diverse} vary prompt templates or exemplars to diversify reasoning, and Self-Contrast~\citep{zhang2024selfcontrast} solves from several ``perspectives'' and uses their inconsistencies as a self-revision checklist. Diversity-of-thought prompting already elicits distinct reasoning approaches, in separate calls (DIV-SE) or within one call (IDIV-SE). OMMM differs in prespecifying a domain-specific strategy set enforced by explicit constraints, without cross-perspective critique; in measuring how this changes error correlation, wrong-answer collisions, and coverage; and in studying how the resulting candidates interact with aggregation (majority vote, adjudication, agreement as confidence). D-FUSEr~\citep{baek2026dfuser} also targets error concentration: it proves that, at fixed accuracy, more concentrated wrong answers lower majority-vote accuracy, trains with a diverse-failure reward, and adds inference-time distributional reflection and anti-votes that also apply to off-the-shelf models. D-FUSEr shapes \emph{which wrong answers} samples produce, which leaves i.i.d.\ coverage unchanged at fixed per-problem accuracy; OMMM instead makes candidates succeed on \emph{different problems}, which provably raises coverage at the same mean success probability on each problem. Distribution-aware aggregators, such as distributional reflection, anti-votes, or our adjudication step, therefore act on a candidate pool that OMMM enlarges, and the two approaches are complementary.

\paragraph{Self-correction, debate, and verification.}
A second family revisits an answer after producing it: self-refinement iterates ``critique-then-improve''~\citep{madaan2023selfrefine,shinn2023reflexion}, though unaided self-correction can fail to improve or even degrade reasoning~\citep{huang2023selfcorrection,kamoi2024selfcorrection}; a single-model alternative instead iterates reasoning until it stabilizes under adversarial probing~\citep{liu2026equilibrium}. Multi-agent debate~\citep{du2024debate,liang2023encouraging} runs several model instances that argue toward consensus, but its diversity again derives from temperature-sampled copies of one model. Process and outcome verifiers~\citep{lightman2023verify} score solutions to guide selection, and a verifier's signal can also supervise other inference-time computation, such as recurrent draft depth in speculative decoding~\citep{liu2027redraft}. Ensembling or fusing \emph{different} models improves over any single one~\citep{jiang2023llmblender,wang2024mixtureofagents}, and consensus across independently trained models can select answers without a trained verifier~\citep{liu2026llms}; both come at the cost of multiple deployments. OMMM needs neither multiple models nor a trained verifier: it obtains decorrelation from a single model's distinct strategies, and its agreement signal is verifier-free. Universal Self-Consistency~\citep{wang2024usc} aggregates free-form outputs with the model itself, and we adopt it for open-ended tasks but otherwise vote directly across strategies.

\paragraph{Ensemble diversity, confidence, and calibration.}
The ambiguity decomposition~\citep{krogh1994ensemble} and the bias--variance--covariance view of ensembles~\citep{dietterich2000ensemble,kuncheva2003diversity} relate ensemble error to member diversity, the principle behind deep ensembles~\citep{lakshminarayanan2017simple} and random forests~\citep{breiman2001random}; for averaged predictions under squared loss the relation is exact, whereas majority-vote accuracy is not determined by pairwise diversity measures~\citep{kuncheva2003diversity}. We bring this lens to LLM reasoning: strategy-forcing produces partly decorrelated members from one model, and we measure their error correlation, coverage, and wrong-answer collisions directly. The same diversity also yields confidence for selective prediction~\citep{geifman2017selective}, which is otherwise hard to elicit from LLMs: verbalized and answer-probability estimates are frequently miscalibrated~\citep{kadavath2022language,tian2023justask,xiong2024can}, and post-hoc calibration~\citep{guo2017calibration} needs held-out data. Cross-strategy agreement sidesteps both, providing a training-free confidence signal at no extra cost.

\section{One Model, Many Minds}
\label{sec:method}

\subsection{The Method}

\paragraph{Strategy-forcing.}
For a problem $x$, OMMM generates $K$ candidate solutions $\{a_1,\dots,a_K\}$, each produced under a distinct \emph{reasoning strategy} $s_k$. A strategy is enforced by a system prompt that (i) names the strategy, (ii) states a \texttt{MUST} constraint (what the model must do), (iii) states a \texttt{MUST NOT} constraint (what it must avoid), and (iv) gives a one-line sketch. For mathematics we use \emph{algebraic, geometric, backward, inductive, analogical} as the canonical $K{=}5$ set (full prompts in Appendix~\ref{app:prompts}). For graduate science (GPQA) we use \emph{first-principles, dimensional analysis, limiting cases, elimination, analogy}, and for code, \emph{top-down, bottom-up, test-first, recursive, iterative}. The strategy set is the only domain-specific component, and the effect does not hinge on its specific members: a disjoint alternative set decorrelates equally well (Appendix~\ref{app:altset}). Crucially, the $K$ generations are mutually independent, so they execute in parallel. OMMM's wall-clock latency is one generation, and its token cost equals $K$ chains, the same budget as self-consistency at $K$ samples.

\paragraph{Aggregation.}
We extract a final answer from each strategy's output and aggregate by \emph{majority vote} under a domain-aware notion of answer equivalence (numeric tolerance, LaTeX/symbolic equivalence via a math checker, MCQ-letter normalization). For closed-form answers, weighting each answer cluster by its size coincides with majority vote, so the two are identical in our tables. The distinction matters only for open-ended outputs (code, free text), where answers are not directly comparable and we fall back to Universal Self-Consistency~\citep{wang2024usc}. Ties are broken toward the earliest-appearing cluster.

\paragraph{Agreement as confidence.}
Define the cross-strategy \emph{agreement} $A(x) = \frac{1}{\binom{K}{2}}\sum_{i<j}\mathbf{1}[a_i \equiv a_j]$, the fraction of strategy pairs that reach the same answer. $A(x){=}1$ means all strategies converge (high confidence), and $A(x)$ near $0$ means they disagree (low confidence). Because strategies are decorrelated, their convergence is strong evidence of correctness, giving a training-free, verifier-free confidence estimate at no extra cost.

\paragraph{Compliance.}
Strategy-forcing only decorrelates if the model actually follows the constraint. We report a \emph{compliance rate} per strategy, the fraction of responses containing the lexical hallmarks of the intended mode (e.g.\ ``equation/solve for'' for algebraic, ``triangle/coordinate'' for geometric), validated against an LLM judge on a subset (Appendix~\ref{app:compliance}).

\subsection{\texorpdfstring{An Ensemble View of Strategy Diversity}{An Ensemble View of Strategy Diversity}}
\label{sec:theory}

We now state what strategy diversity guarantees, and the ordering of error correlation that our experiments test.

\paragraph{What strategy diversity guarantees.}
The ambiguity decomposition~\citep{krogh1994ensemble} guarantees a diversity benefit only for averaging real-valued predictions under squared loss. For plurality voting, majority-vote accuracy at fixed individual accuracy also depends on higher-order dependence and on whether wrong answers coincide~\citep{kuncheva2003diversity}, and independence can even hurt (with $K{=}5$, accuracy $0.4$ and every incorrect attempt returning the same wrong answer, independent attempts give a correct majority with probability $0.32$, identical ones $0.40$). What diversity does guarantee concerns coverage: generations are conditionally independent given the problem, so candidates that solve $x$ with probabilities $q_k(x)$ have coverage $1-\prod_k(1-q_k(x)) \ge 1-(1-\bar q(x))^K$ by AM--GM, with equality only when all $q_k(x)$ are equal, as under i.i.d.\ sampling. Pairwise error correlation, measured across problems, summarizes this complementarity (for $K{=}2$ it fixes coverage given the two accuracies), but for $K>2$ coverage also depends on higher-order joint failure, and whether coverage becomes accuracy depends on the aggregator.

\paragraph{Coverage and effective ensemble size.}
Let $p$ be a member's accuracy. Under independence, the probability that at least one of $K$ members is correct, the \emph{coverage}, is $1-(1-p)^K$. In general coverage is $1-P(\text{all }K\text{ fail})$, which depends on the full joint failure distribution, not only on pairwise correlation; we report it directly. For description we also give the variance-based effective sample size $K_{\mathrm{eff}} = K/\!\left(1+(K-1)\rho\right)$ under an equicorrelation approximation, but do not use it to derive or predict coverage. For example, at $K{=}5$, $\rho{=}0.6$ gives $K_{\mathrm{eff}}{\approx}1.5$ and $\rho{=}0.2$ gives $K_{\mathrm{eff}}{\approx}2.8$, which illustrates why additional highly correlated samples add little.

\paragraph{The correlation hierarchy (hypothesis).}
We hypothesize an ordering of error correlation by diversity source:
\[
\rho(\text{temperature}) \;\approx\; \rho(\text{prompt-variation}) \;>\; \rho(\text{strategy-forcing}) \;>\; \rho(\text{cross-model}).
\]
Temperature merely perturbs token selection along the \emph{same} computational path, and prompt variation changes the surface form while the model still applies its default strategy, so both \emph{surface} sources should leave errors strongly correlated. Strategy-forcing changes the \emph{computation itself}, so an algebraic error and a geometric error arise from different computations and should coincide less often, the mechanism we also expect to decorrelate a cross-model ensemble, which is why we expect strategy-forcing to fall between the surface sources and the cross-model floor. This ordering is our central empirical claim, tested directly in our experiments and underpinning the accuracy and confidence results that follow.

\section{Experimental Setup}
\label{sec:experiments}

\paragraph{Benchmarks.}
We evaluate on competition mathematics (\textbf{MATH-500}; \citealp{hendrycks2021math}), olympiad math (\textbf{AIME 2024} and \textbf{2025}; \citealp{aime2024}), graduate science (\textbf{GPQA-Diamond}; \citealp{rein2024gpqa}), code generation graded by held-out unit tests (\textbf{HumanEval}; \citealp{chen2021humaneval}), and a near-saturated commonsense MCQ control (\textbf{ARC-Challenge}; \citealp{clark2018arc}). The core correlation experiment uses MATH-500, AIME, and GPQA, where genuine errors exist to decorrelate.

\paragraph{Models.}
The correlation experiment fixes the reasoner at Claude Sonnet 4.6 for a clean single-model measurement, and the cross-model condition draws one attempt each from five different deployments (Claude Sonnet 4.6, Qwen3-235B, DeepSeek V3.2, Kimi K2.5, Qwen3-Next-80B). Accuracy experiments span three reasoners (Claude Sonnet 4.6, Qwen3-235B, DeepSeek V3.2), and the model-size ablation adds a Qwen ladder (32B $\to$ Next-80B $\to$ 235B). Grading uses symbolic/LaTeX equivalence for math, unit-test execution for code, and exact match for MCQ.

\paragraph{Baselines and protocol.}
All methods are matched at $K{=}5$ generations per problem unless noted. We compare against Self-Consistency ($K{=}5,8$), DiVeRSe-style prompt diversity ($K{=}5$), Self-Contrast~\citep{zhang2024selfcontrast}, multi-agent debate~\citep{du2024debate}, and a five-model cross-model vote. The four diversity conditions in the correlation experiment each produce exactly $K{=}5$ independent attempts: temperature sampling at five temperatures, five prompt rephrasings, five strategies, and five models. Error correlation is the pairwise Phi coefficient~\citep{guttman1945phi} on the binary correct/incorrect outcomes. We report mean off-diagonal $\rho$, $K_{\mathrm{eff}}$, and Coverage@$k$, with bootstrap confidence intervals and permutation tests for $\rho$ differences (Appendix~\ref{app:significance}). Full benchmark sizes, decoding settings, compute-matching, extraction, and grading details are in Appendix~\ref{app:setup}.

\section{Results}
\label{sec:results}

We present the results as a chain from mechanism to payoffs: forcing distinct strategies decorrelates a single model's errors, OMMM's majority-vote accuracy is broadly comparable to the compute-matched baselines, and its candidates benefit more from adjudication than self-consistency samples, and the cross-strategy agreement it produces is a training-free confidence signal that supports agreement-gated cascades (Appendix~\ref{sec:res-cascade}). Ablations of the constraint and the allocation are in Appendix~\ref{app:ablations}.

\subsection{Strategy-Forcing Decorrelates a Single Model's Errors}
\label{sec:res-corr}

\begin{table}[t]
\caption{\textbf{Mean pairwise error correlation $\rho$ by diversity source} (lower is better; $K{=}5$, mean over MATH-500, AIME-24, GPQA). \textbf{Bold} marks the best \emph{single-model} source, while cross-model is a five-deployment reference floor and is excluded from the single-model comparison. At the $4{,}096$-token cap, strategy-forcing has the lowest correlation among single-model sources for all four reasoners, partway to that floor, lifting $K_{\mathrm{eff}}$ (Sonnet) from $1.35$ to $1.48$. With a $30$K-token cap (bottom block; cross-model $0.46$ for all three), it holds for Sonnet and Qwen3-235B but not DeepSeek-V3.2.}
\label{tab:correlation}
\centering\small
\setlength{\tabcolsep}{5pt}
\begin{adjustbox}{max width=\linewidth}
\begin{tabular}{lccccc}
\toprule
& \multicolumn{4}{c}{Mean $\rho$ per reasoner} & Sonnet 4.6 \\
\cmidrule(lr){2-5}
Diversity source & Sonnet 4.6 & Qwen3-235B & DeepSeek V3.2 & Kimi-K2-Thinking & $K_{\mathrm{eff}}$ \\
\midrule
Temperature & 0.69 & 0.77 & 0.63 & 0.57 & 1.35 \\
Prompt variation & 0.71 & 0.73 & 0.66 & 0.61 & 1.30 \\
\textbf{Strategy-forcing (ours)} & \textbf{0.60} & \textbf{0.70} & \textbf{0.57} & \textbf{0.44} & \textbf{1.48} \\
Cross-model & 0.43 & 0.45 & 0.45 & 0.45 & 1.85 \\
\midrule
\multicolumn{6}{@{}l}{\emph{$30$K-token cap (Appendix~\ref{app:fullbudget-ommm})}} \\
Temperature & 0.62 & 0.66 & \textbf{0.58} & -- & -- \\
Prompt variation & 0.68 & 0.64 & \textbf{0.58} & -- & -- \\
\textbf{Strategy-forcing (ours)} & \textbf{0.51} & \textbf{0.57} & 0.61 & -- & -- \\
\bottomrule
\end{tabular}
\end{adjustbox}
\end{table}

\begin{figure}[t]
\centering
\includegraphics[width=\linewidth]{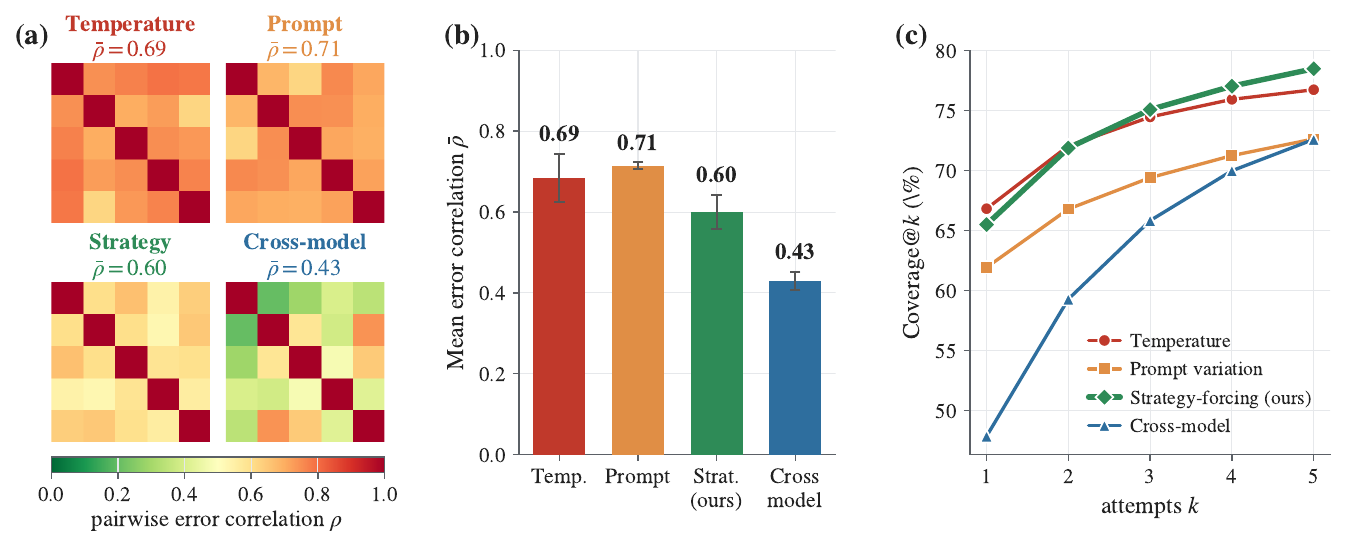}
\caption{\textbf{Strategy-forcing decorrelates a single model's errors.} \textbf{(a)} Pairwise error-correlation matrices ($5\times5$, Claude Sonnet 4.6): temperature and prompt variation stay warm (correlated), strategy-forcing cools toward the cross-model ensemble. \textbf{(b)} Mean correlation $\bar\rho$ across MATH-500, AIME, GPQA (error bars: standard error over the three benchmarks). \textbf{(c)} Coverage@$k$ (Sonnet 4.6): strategy-forcing (green) is highest of the four sources, since it decorrelates without sacrificing accuracy, whereas the cross-model ensemble includes weaker models.}
\label{fig:mechanism}
\end{figure}

\paragraph{The correlation hierarchy.}
Table~\ref{tab:correlation} reports mean pairwise error correlation $\rho$ for the four ways of generating $K{=}5$ attempts on the same problems, with the reasoner fixed at Claude Sonnet 4.6, and Figure~\ref{fig:mechanism}(a,b) visualizes the same measurement as per-source correlation matrices and their pooled means. The ordering is: the two single-model \emph{surface} sources, temperature ($\bar\rho{=}0.69$) and prompt rephrasing ($\bar\rho{=}0.71$), leave errors strongly correlated (warm matrices), \emph{strategy-forcing} drops correlation substantially to $\bar\rho{=}0.60$, and a true five-model ensemble reaches $\bar\rho{=}0.43$. In the descriptive $K_{\mathrm{eff}}$ summary this corresponds to $1.35$ (temperature), $1.48$ (strategy-forcing) and $1.85$ (cross-model). Temperature and prompt variation are statistically indistinguishable, while forcing a new \emph{strategy} lowers the correlation. At this cap the ordering holds in the point estimates for all four reasoners, and at the $30$K-token cap for Sonnet and Qwen3-235B but not DeepSeek-V3.2 (Table~\ref{tab:correlation}); and a bootstrap over problems (Appendix~\ref{app:significance}) shows that strategy-forcing has significantly lower correlation than prompt variation for Sonnet, DeepSeek, and Kimi (but not Qwen3-235B); it remains significantly above the cross-model floor for the three non-reasoning models and is statistically indistinguishable from that floor for Kimi, while the gap to temperature is consistent in sign for all four reasoners but, pooled, significant only for Kimi-K2-Thinking. The cross-cell analysis below relates lower correlation to larger ensemble gains without resting on any single pairwise test.

\paragraph{Coverage on Claude Sonnet 4.6.}
Decorrelation only helps if it does not come at the cost of individual accuracy. Figure~\ref{fig:mechanism}(c) plots Coverage@$k$, the fraction of problems solved by at least one of $k$ attempts, averaged over the three benchmarks. For Sonnet, strategy-forcing is the best of the four sources: Coverage@5 reaches $78.5\%$, above temperature ($76.7\%$), prompt variation ($72.6\%$), and even the cross-model ensemble ($72.6\%$). This is because strategy-forcing keeps high per-attempt accuracy ($65.5\%$, near temperature's $66.8\%$) \emph{while} decorrelating, whereas the cross-model ensemble's mixed-strength members drag individual accuracy to $47.9\%$. Its low correlation reflects genuine architectural diversity and is free of weak-model dilution: it persists when the ensemble is restricted to its strongest deployments, where OMMM still leads on coverage at matched size (Appendix~\ref{app:matched}). With a $30$K-token cap the effect is model-dependent (Table~\ref{tab:correlation}), so we view strategy-forcing as a source of within-model error diversity, not a general substitute for cross-model diversity.

\paragraph{Other reasoners.}
At the $4{,}096$-token cap, Table~\ref{tab:correlation} shows the same ordering on Qwen3-235B and DeepSeek V3.2, and on Kimi-K2-Thinking, a model that already deliberates internally. On Kimi-K2-Thinking, strategy-forcing reaches $\bar\rho{=}0.44$, statistically indistinguishable from the cross-model reference ($0.45$; $p{=}0.84$, Appendix~\ref{app:significance}; $4{,}096$-token cap, not re-run at the expanded cap). This suggests that externally imposed strategies can add decorrelation beyond a model's own internal deliberation.

\paragraph{Decorrelation, ensemble gain, and complementarity.}
Two further analyses relate the decorrelation to the gain (Appendices~\ref{app:causal},~\ref{app:complementarity}). The first is across all $48$ (model, benchmark, source) cells: the ensemble gain (coverage minus individual accuracy) falls with $\bar\rho$ ($r{=}{-}0.53$, $p{=}10^{-4}$), an association across sources and models, and the descriptive $K_{\mathrm{eff}}$ summary tracks measured Coverage@5 closely ($r{=}0.99$, an empirical fit). The second establishes complementarity, showing the strategies are far from noisy copies: on Sonnet math, the chance a strategy is right given another failed is $29$--$52\%$, so on problems the best single strategy misses another rescues $59\%$ ($32\%$ on Qwen3-235B), and the weakest strategy individually (inductive) is among the best \emph{rescuers}, so low individual accuracy does not imply redundancy.

\subsection{\texorpdfstring{Ensemble Accuracy at Matched Compute}{Ensemble Accuracy at Matched Compute}}
\label{sec:res-acc}

\paragraph{Accuracy against eight baselines.}
Table~\ref{tab:accuracy} compares OMMM against eight baselines at a $4{,}096$-token cap per generation, all compute-matched at $K{=}5$ generations except where a baseline is intrinsically more expensive (debate, self-correction). Against the compute-matched single-model baselines (self-consistency, prompt-diversity, Self-Contrast), OMMM is competitive but not uniformly better: for Sonnet it leads on AIME-2025 and is within noise of the best elsewhere (other reasoners in Appendix~\ref{app:additional}). Debate and multi-round self-correction reach higher raw accuracy on the easier benchmarks at higher token cost, and on AIME their edge over OMMM is within noise (Sonnet AIME-2024 debate $93.3$ vs.\ OMMM $86.7$, paired bootstrap $p{=}0.43$). The five-deployment cross-model vote is higher on the near-saturated MATH, HumanEval, and ARC and lower on AIME-2024 ($66.7$ vs.\ $86.7$) and GPQA ($31.3$ vs.\ $35.9$). At a $30$K-token cap (Appendix~\ref{app:fullbudget-ommm}), plain majority-vote OMMM is broadly comparable to self-consistency, and with the same adjudication applied to both it is $2.6$ points [$0.7$, $4.7$] more accurate on pooled competition math.

\begin{table}[t]
\caption{\textbf{Accuracy ($\%$) at matched compute} (Claude Sonnet 4.6; $K{=}5$ generations). \textbf{Bold} marks the best compute-matched value (top block), and OMMM leads on AIME-2025 ($70.0$ vs.\ $60.0$) while remaining within noise of the best elsewhere. The higher-compute references ($\dagger$) and the five-deployment cross-model vote ($\ddagger$) are shown for context and are excluded from the compute-matched comparison. For Sonnet's closed-form answers the agreement-weighted vote coincides with plain majority vote, and the two diverge only on open-ended ties (Qwen3-235B and DeepSeek V3.2).}
\label{tab:accuracy}
\centering\small
\setlength{\tabcolsep}{5pt}
\begin{tabular}{lcccccc}
\toprule
Method & MATH & AIME-24 & AIME-25 & GPQA & HumanEval & ARC \\
\midrule
Self-Consistency (5) & 95.6 & \textbf{86.7} & 60.0 & 34.5 & 98.2 & 97.3 \\
DiVeRSe-prompts (5) & \textbf{96.8} & \textbf{86.7} & 66.7 & \textbf{36.0} & 97.6 & 97.8 \\
Self-Contrast & 96.2 & \textbf{86.7} & 63.3 & 30.3 & 97.6 & 97.8 \\
\textbf{OMMM (ours)} & 95.8 & \textbf{86.7} & \textbf{70.0} & 35.9 & 98.2 & 97.5 \\
Cross-model vote (5)$^\ddagger$ & \textbf{96.8} & 66.7 & 60.0 & 31.3 & \textbf{98.8} & \textbf{98.0} \\
\midrule
\multicolumn{7}{l}{\emph{Higher-compute references ($\dagger$)}} \\
Self-Consistency (8)$^\dagger$ & 96.0 & 86.7 & 60.0 & 36.0 & 99.4 & 97.5 \\
Self-Correction$^\dagger$ & 96.4 & 86.7 & 70.0 & 34.0 & 98.8 & 97.5 \\
Self-Correction-multi$^\dagger$ & 97.0 & 93.3 & 70.0 & 33.0 & 98.8 & 98.1 \\
Multi-Agent Debate$^\dagger$ & 98.2 & 93.3 & 83.3 & 36.0 & 99.4 & 97.8 \\
\bottomrule
\end{tabular}
\end{table}

\paragraph{Coverage headroom and the aggregation bottleneck.}
OMMM's \emph{coverage}@5 exceeds its majority-vote accuracy: on AIME-2024 (Sonnet) Coverage@5 in the correlation runs is $96.7\%$, while majority vote in the accuracy runs (Table~\ref{tab:accuracy}) is $86.7\%$, and on GPQA $47.0\%$ vs.\ $35.9\%$. Measured on the same candidates at a $30$K-token cap (Table~\ref{tab:adjudication}), Coverage@5 is $91.0$ / $87.9$ / $86.9\%$ versus $81.7$ / $82.1$ / $78.3\%$ majority vote (Sonnet / Qwen3-235B / DeepSeek-V3.2). The decorrelated strategies solve far more problems than the vote captures, so the bottleneck lies in aggregation, and the cross-strategy confidence signal exploits exactly this gap.

\paragraph{Pareto efficiency.}
Figure~\ref{fig:payoff}(b) sweeps the generation budget $K$ for OMMM (more strategies) and self-consistency (more temperature samples) at matched tokens on AIME-2024. At the $4{,}096$-token cap, OMMM is at or above self-consistency at every budget in this sweep, from $33.3$ vs.\ $30.0$ at $K{=}2$ to $40.0$ vs.\ $33.3$ at $K{=}10$: the same token budget buys more accuracy spent on diverse strategies than on repeated samples. On the saturated MATH-500 the two curves coincide, where there is no headroom (Figure~\ref{fig:scaling_app}).

\subsection{Cross-Strategy Agreement Is a Calibrated Confidence Signal}
\label{sec:res-conf}

\begin{figure}[t]
\centering
\includegraphics[width=\linewidth]{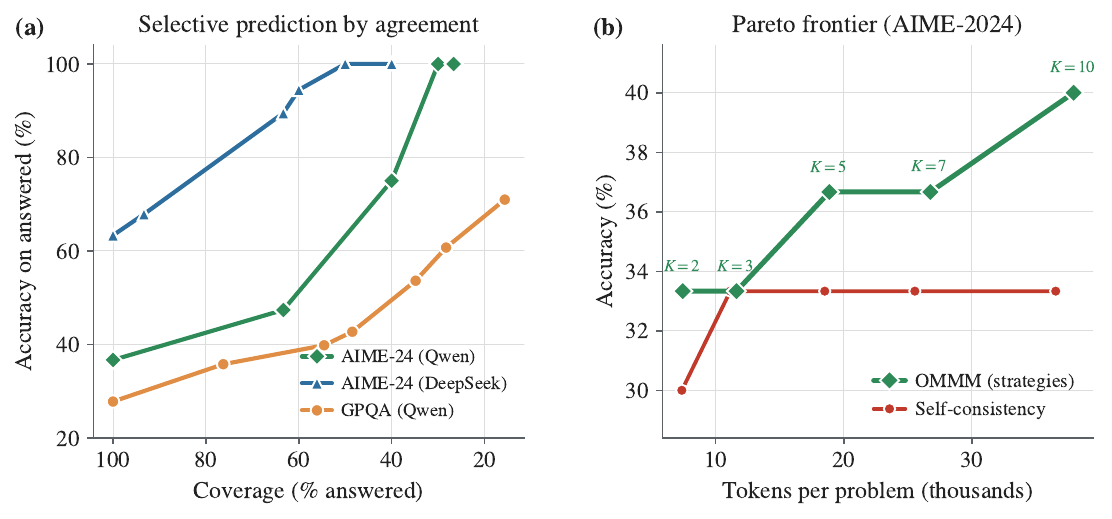}
\caption{\textbf{Two payoffs of decorrelation.} \textbf{(a)} Selective prediction: abstaining when strategies disagree (moving right-to-left) sharply raises accuracy on the answered problems, on AIME-2024 from $37\%$ to $100\%$, with dotted lines showing answer-all accuracy. \textbf{(b)} Pareto frontier (AIME-2024): spending a token budget on diverse strategies (OMMM, green) is at or above spending it on repeated temperature samples (self-consistency, red) at every budget ($4{,}096$-token cap).}
\label{fig:payoff}
\end{figure}

\paragraph{Agreement among decorrelated strategies signals correctness.}
Because the strategies are decorrelated, their \emph{agreement} is strong evidence of correctness in a way that agreement among correlated samples is not. Figure~\ref{fig:payoff}(a) and Table~\ref{tab:selective} report selective prediction: abstaining on problems where strategies disagree sharply raises accuracy on the rest. On AIME-2024 (Qwen3-235B) accuracy climbs from $37\%$ over all problems to $100\%$ on the $27\%$ of problems with high agreement ($A\!\geq\!0.6$), and remains $100\%$ on the $13\%$ where all five strategies converge ($A\!=\!1$). On GPQA, it rises from $28\%$ to $71\%$ on the $16\%$ of unanimous problems. This yields a free, training-free, verifier-free triage rule: answer when the strategies concur, and abstain or escalate when they do not.

\begin{table}[t]
\caption{\textbf{Selective prediction via cross-strategy agreement.} Accuracy on answered problems rises sharply as we restrict to higher agreement, with coverage (fraction answered) in parentheses. Agreement turns OMMM into a reliable selective predictor at no extra cost. For AIME-24 the answered counts are $n=8$, $18$, $15$ at $A\geq0.6$ and $n=4$, $14$, $12$ at $A=1.0$ for Qwen3-235B, Sonnet 4.6, and DeepSeek-V3.2, so the $100\%$ figures carry wide intervals, particularly for the smaller unanimous subsets; the result is the consistent direction across all nine cells.}
\label{tab:selective}
\centering\small
\begin{tabular}{llccc}
\toprule
Model & Bench & Answer all & $A\!\geq\!0.6$ & $A\!=\!1.0$ \\
\midrule
\multirow{3}{*}{Qwen3-235B} & AIME-24 & 37 & 100 (27\%) & 100 (13\%) \\
 & GPQA & 28 & 61 (28\%) & 71 (16\%) \\
 & MATH & 94 & 98 (91\%) & 98 (82\%) \\
\cmidrule(lr){1-5}
\multirow{3}{*}{Sonnet 4.6} & AIME-24 & 87 & 100 (60\%) & 100 (47\%) \\
 & GPQA & 36 & 53 (55\%) & 63 (37\%) \\
 & MATH & 96 & 98 (97\%) & 98 (92\%) \\
\cmidrule(lr){1-5}
\multirow{3}{*}{DeepSeek V3.2} & AIME-24 & 63 & 100 (50\%) & 100 (40\%) \\
 & GPQA & 34 & 56 (37\%) & 73 (18\%) \\
 & MATH & 96 & 97 (94\%) & 98 (86\%) \\
\bottomrule
\end{tabular}
\end{table}

\paragraph{Calibration relative to vote frequency.}
Agreement is also better \emph{calibrated} than the standard self-consistency confidence (winning-answer vote frequency). On the hard benchmark GPQA, where a confidence signal is actually needed, agreement has markedly lower Expected Calibration Error (ECE, the gap between stated confidence and empirical accuracy) for every model (e.g.\ Sonnet $0.21$ vs.\ $0.36$; DeepSeek $0.13$ vs.\ $0.26$), while on near-saturated benchmarks both signals are trivially well-calibrated. The advantage is benchmark-dependent: agreement is not better calibrated on every AIME cell (full ECE table and reliability curves in Appendix~\ref{app:additional}).

\subsection{Agreement-Gated Cascades Convert Calibration into Compute Savings}
\label{sec:res-cascade}

\begin{figure}[t]
\centering
\includegraphics[width=\linewidth]{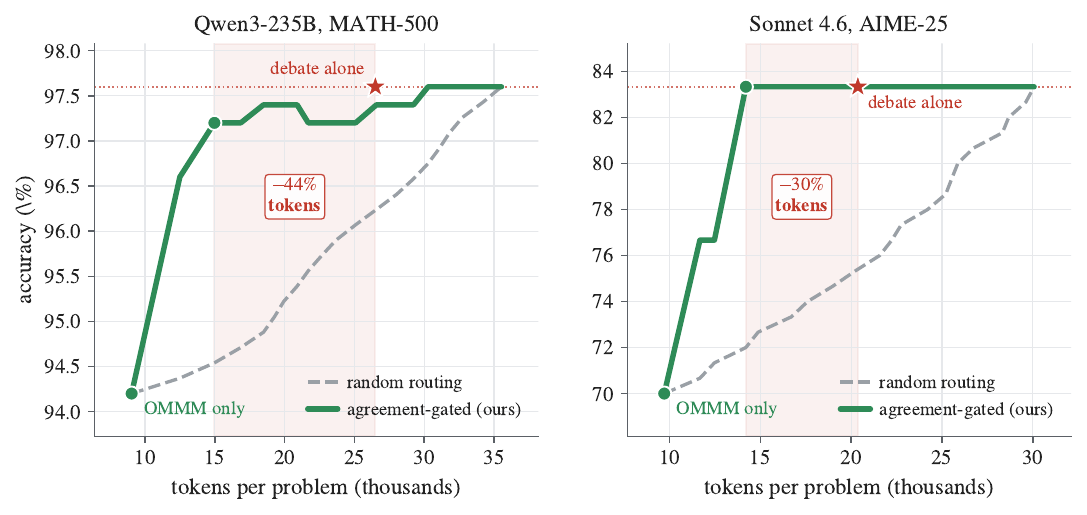}
\caption{\textbf{Agreement-gated cascades convert the confidence signal into compute savings.} Cost--accuracy frontier (green) as the agreement threshold sweeps the escalation fraction: the left endpoint is plain OMMM (escalate nothing), and escalating the lowest-agreement problems first moves rightward toward debate-level accuracy (red star, debate on every problem). The frontier lies well above the random-routing baseline (grey dashed) at every budget.}
\label{fig:cascade}
\end{figure}

The calibration result has a direct system-level use. If agreement reliably flags the problems a single model gets wrong, it can \emph{route} compute: answer cheaply with OMMM when the strategies agree, and escalate only the low-agreement problems to an expensive method, here multi-agent debate. We evaluate this offline on the same problems: below an agreement threshold a problem takes debate's answer at debate's cost, otherwise OMMM's, and sweeping the threshold traces the cost--accuracy frontier of Figure~\ref{fig:cascade}.

Routing by agreement reaches debate-level accuracy while paying for debate on only a fraction of problems. On Qwen3-235B / MATH-500, escalating the lowest-agreement $10\%$ matches debate's accuracy ($97.2$ vs.\ $97.6$) at $56\%$ of debate's token cost, and on Sonnet / AIME-2025, escalating $15\%$ reaches debate's full $83.3\%$ at $70\%$ of its cost. The saving derives from \emph{which} problems are escalated, beyond the mere fact of escalation: at the same fraction, random routing reaches only $94.5\%$ and $72.0\%$. The effect tracks compliance, and where agreement is poorly calibrated the cascade saves little (Appendix~\ref{app:additional}). OMMM is not more accurate than debate. Its agreement signal simply lets the cheap method stand in wherever the two would agree anyway.

\section{Conclusion}
\label{sec:conclusion}

Test-time scaling has leaned on \emph{sampling more}, but samples from one model at one prompt fail the same way: their errors are correlated, and that correlation, more than the sample count, is what caps accuracy. We show that the diversity that breaks it can be \emph{structural}. Forcing a single model through different reasoning strategies decorrelates its errors more than temperature or prompt variation for some models, partway toward the floor set by a true multi-model ensemble. Under majority voting OMMM is broadly comparable to the compute-matched baselines; with the same adjudication applied to both, it improves on self-consistency at $1.03$--$1.28\times$ the tokens, and its cross-strategy agreement is a free confidence signal whose calibration advantage is benchmark-dependent. In practice, OMMM is a way to build a complementary candidate pool from one model, which aggregators that use more than the vote count convert into accuracy.

\paragraph{Limitations.}
OMMM needs a hand-designed strategy set per domain, though the choice is forgiving (a disjoint set decorrelates equally well), and its benefit is bounded by compliance: a model that reverts to its default reasoning recovers temperature sampling's high correlation, so OMMM works best on instruction-following frontier models. Where all strategies share one necessary insight, forcing different paths cannot help. Automatic strategy discovery and problem-adaptive routing are natural next steps.

\subsection*{AI use statement}
In this work, we used generative AI tools for designing or providing feedback on research methodology or experiments, implementing methods, and interpreting results. We have not used generative AI tools for generating synthetic data sets, developing theoretical models or conceptual frameworks, formulating mathematical claims, providing critical ingredients for proving mathematical claims, assisting in the writing of proofs, or proposing or refining hypotheses. Assisting with translation, cleaning and reformatting datasets, and supporting qualitative and thematic data analysis are not applicable to this work. Additionally, we used generative AI tools for editing the paper to improve readability and for identifying relevant literature. We have reviewed all AI-assisted work. LLM-generated code was verified and tested for correctness, AI-suggested interpretations were checked against outputs, and AI-identified references were verified against their source records. We take responsibility for the final content of this work, including text, claims or artifacts produced with the aid of generative AI.

\subsection*{Reproducibility Statement}
OMMM is implemented entirely through prompting, with no fine-tuning or training. The strategy prompts (Appendix~\ref{app:prompts}), aggregation and agreement rules (\S\ref{sec:method}), and all benchmarks (MATH-500, AIME 2024/2025, GPQA, HumanEval, ARC-Challenge) with their splits and problem counts are documented in \S\ref{sec:experiments}. Grading uses symbolic equivalence for math, unit-test execution for code, and exact match for MCQ. The four diversity conditions, the Phi-coefficient correlation analysis, and the bootstrap/permutation procedures are specified in \S\ref{sec:experiments} and Appendix~\ref{app:significance}. Decoding settings, the temperature sweep, compute-matching, and answer extraction are detailed in Appendix~\ref{app:setup}. We release all strategy configurations and prompts. All models are accessed through a hosted inference API, so outputs may shift across provider-side updates. However, the correlation and accuracy experiments include \emph{open-weight} reasoners (Qwen3-235B, Qwen3-Next-80B, Qwen3-32B, DeepSeek V3.2), which can be served locally to reproduce the protocol independently of any provider.

\bibliography{nliu}
\bibliographystyle{iclr2026_conference}

\appendix

\section{Experimental Setup Details}
\label{app:setup}

\paragraph{Benchmarks and sizes.}
We use the standard test splits: MATH-500 ($500$ competition problems), AIME~2024 and AIME~2025 ($30$ problems each), GPQA-Diamond ($198$ graduate-science questions), HumanEval ($164$ programming problems), and ARC-Challenge ($1{,}172$ commonsense MCQ). GPQA is evaluated in its open-ended (boxed-answer) form instead of as multiple choice, so a strategy must \emph{produce} the answer instead of selecting it. The core correlation experiment uses MATH-500, AIME-2024, and GPQA, the benchmarks with enough genuine errors to make correlation meaningful (ARC and GSM8K-style tasks are near-saturated, leaving little error mass to decorrelate).

\paragraph{Models and decoding.}
The reasoners are Claude Sonnet 4.6, Qwen3-235B-A22B, and DeepSeek V3.2, and the model-size ladder adds Qwen3-32B and Qwen3-Next-80B-A3B. The cross-model condition and cross-model-vote baseline draw one attempt each from five separate deployments: Claude Sonnet 4.6, Qwen3-235B, DeepSeek V3.2, Kimi K2.5, and Qwen3-Next-80B. Unless noted we decode at temperature $0.7$ with a $4096$-token cap, while the temperature-diversity condition instead sweeps five temperatures in $\{0.2,0.4,0.6,0.8,1.0\}$ (the hosted models cap temperature at $1.0$). All models are served through a single hosted inference API behind one client interface. Each generation in a $K{=}5$ method is an independent request, so the $K$ attempts are dispatched concurrently and OMMM's wall-clock latency is one generation.

\paragraph{Compute matching.}
The four diversity conditions and the primary baselines all spend exactly $K{=}5$ generations per problem, so comparisons reflect how a fixed budget is \emph{allocated}. Three baselines are intrinsically more expensive and are marked $\dagger$ in the accuracy tables: Self-Consistency-8 ($8$ samples), multi-round Self-Correction ($1{+}3$ sequential generations), and multi-agent debate ($2$ agents $\times 3$ rounds $+$ judge). At a $30$K-token cap, multi-agent debate spends $2.1$--$2.2\times$ the measured tokens of OMMM-5 pooled over problems ($1.4$--$2.5\times$ per benchmark; Appendix~\ref{app:fullbudget-ommm}). The cross-model vote ($\ddagger$) spends $5$ generations but across five \emph{separate} model deployments.

\paragraph{Prompt-variation and rephrasings.}
For the prompt-variation condition we generate five meaning-preserving rephrasings of each problem once (using the same reasoner at temperature $0.7$), cache them, and then solve each rephrasing under the neutral CoT prompt. The rephrasing instruction explicitly forbids changing the quantities or the answer.

\paragraph{Answer extraction and grading.}
Each solution is required to end with a \texttt{FINAL ANSWER:} line. We extract the answer by regex (boxed expression, final-answer line, or trailing number/ letter as appropriate) and fall back to a cheap LLM extraction only when the regex fails. Grading is by symbolic/LaTeX equivalence for math (fractions, radicals, $\pi$, etc.), exact integer match for AIME, sandboxed unit-test execution for HumanEval, and letter/string match for MCQ. The \emph{same} equivalence relation is used for cross-strategy agreement, so two answers that grade as equal also count as agreeing.

\paragraph{Aggregation and agreement.}
Majority vote clusters answers under the equivalence above and returns a representative of the largest cluster (ties broken toward the earliest cluster). Agreement $A(x)$ is the fraction of the $\binom{K}{2}$ strategy pairs whose answers fall in the same cluster, and the agreement-weighted variant weights clusters by size. For HumanEval, code is graded by executing it against held-out unit tests, which yields only a pass/fail outcome without a distribution over distinct answers. Cross-strategy agreement is informative precisely because wrong strategies scatter across \emph{different} wrong answers (so convergence is evidence of correctness). With only pass/fail, ``agreement'' collapses into the fraction of strategies that pass, which is simply accuracy and carries no independent confidence information. We therefore omit HumanEval from the calibration analysis.

\section{Strategy Prompts}
\label{app:prompts}

Each strategy is enforced by a system prompt naming the strategy, a \texttt{MUST} constraint, a \texttt{MUST NOT} constraint, and a one-line sketch. We reproduce the mathematics set verbatim, and the science and code sets follow the same template.

\begin{promptbox}[Algebraic]
You solve problems using ONLY algebraic and symbolic manipulation.\\
- You MUST set up equations, inequalities, or symbolic expressions before computing.\\
- You MUST manipulate symbols step-by-step to reach the answer.\\
- You MUST NOT use geometric intuition, diagrams, or spatial reasoning.\\
- You MUST NOT try examples or look for patterns empirically.\\
If the problem seems geometric, translate it into coordinates and algebra first.
\end{promptbox}

\begin{promptbox}[Geometric]
You solve problems using geometric and spatial reasoning.\\
- You MUST reason about shapes, distances, areas, transformations, or coordinate geometry.\\
- You MUST reference geometric objects (points, lines, regions, graphs).\\
- You MUST NOT lead with pure algebraic manipulation.\\
If the problem seems purely algebraic, find the geometric interpretation first.
\end{promptbox}

\begin{promptbox}[Backward / goal-directed]
You solve problems by working BACKWARD from the answer.\\
- Your FIRST sentence must describe what form the answer takes.\\
- You MUST start from the goal and work backward toward the givens.\\
- You MUST NOT solve forward from the problem statement.\\
At each step, ask ``what would need to be true for this to hold?''
\end{promptbox}

\begin{promptbox}[Inductive / empirical]
You solve problems by trying specific cases and finding patterns.\\
- You MUST try at least 3 specific small cases before generalizing.\\
- You MUST explicitly state the pattern and verify it on 1 additional case.\\
- You MUST NOT jump to a formula without empirical evidence first.
\end{promptbox}

\begin{promptbox}[Analogical]
You solve problems by mapping to a simpler or well-known problem.\\
- You MUST explicitly name a simpler/known problem this is analogous to.\\
- You MUST solve the analogue first and state the mapping (what corresponds to what).\\
- You MUST NOT solve the problem directly without identifying an analogue.
\end{promptbox}

The science set (GPQA) is \{first-principles, dimensional analysis, limiting cases, elimination, analogy\}, and the code set (HumanEval) is \{top-down, bottom-up, test-first, recursive, iterative\}. For $K>5$ scaling we extend the math set with \{estimation, case-analysis, symmetry, constraint-satisfaction, metacognitive\}.

\section{Strategy Compliance}
\label{app:compliance}

Strategy-forcing only decorrelates if the model follows the constraint. We measure a keyword-based compliance rate, the fraction of responses containing the lexical hallmarks of the intended mode, and validate it against an LLM judge on a random subset of $40$ responses per strategy (the judge sees the strategy's \texttt{MUST} requirement and answers YES/NO). Table~\ref{tab:compliance} reports the keyword rate, and the LLM judge agrees with it on $80$--$98\%$ of cases for the frontier reasoners. Compliance is near-ceiling for Claude Sonnet 4.6 ($99.8\%$ mean) and high for Qwen3-235B ($97.4\%$), confirming that the measured decorrelation reflects genuinely different computations and is not produced by the model ignoring the prompt. The smaller Qwen3-32B is markedly less compliant ($89.3\%$ mean, and only $59.4\%$ on the demanding \emph{backward} strategy), a direct mechanism for the weaker OMMM benefit on small models (Table~\ref{tab:model-size}): a constraint the model cannot follow yields no new computation, hence no decorrelation.

\begin{table}[ht]
\caption{\textbf{Keyword-based strategy-compliance rate ($\%$)}, math benchmarks. Validated against an LLM judge (per-strategy judge agreement $80$--$98\%$ on frontier models). Compliance falls on the smallest model, explaining its smaller ensemble benefit.}
\label{tab:compliance}
\centering\small
\begin{tabular}{lccc}
\toprule
Strategy & Qwen3-235B & Sonnet 4.6 & Qwen3-32B \\
\midrule
algebraic & 100.0 & 99.6 & 99.8 \\
analogical & 100.0 & 100.0 & 99.8 \\
backward & 87.4 & 100.0 & 59.4 \\
geometric & 99.4 & 99.8 & 96.2 \\
inductive & 100.0 & 99.8 & 91.2 \\
\midrule
\textbf{Mean} & 97.4 & 99.8 & 89.3 \\
\bottomrule
\end{tabular}
\end{table}

\section{Statistical Significance}
\label{app:significance}

Each comparison uses an appropriate test. For accuracy differences between two methods on the same problems we use a paired bootstrap ($10{,}000$ resamples) for a 95\% CI on the difference and a two-sided $p$-value, plus the exact McNemar test on per-problem agreement. For differences in mean pairwise error correlation $\rho$ between two diversity conditions we resample problems ($10{,}000$ bootstrap replicates), recompute each condition's mean off-diagonal $\rho$, and report the difference, its 95\% CI, and a two-sided bootstrap $p$-value. Calibration differences (ECE) use a paired bootstrap on the ECE difference.

\paragraph{Significance of the correlation hierarchy.}
Table~\ref{tab:sig} reports, per reasoner, the bootstrap 95\% CI on each source's mean $\rho$ (pooled over MATH-500, AIME-2024, GPQA) and the signed difference of strategy-forcing against each other source. The qualitative ordering $\rho(\text{temp})\!\approx\!\rho(\text{prompt})>\rho(\text{strategy})>\rho(\text{cross-model})$ holds in the point estimates for \emph{all four} reasoners at the $4{,}096$-token cap (at the $30$K cap, for Sonnet and Qwen3-235B but not DeepSeek-V3.2; Table~\ref{tab:corr-full}). Statistically, the two robust comparisons are (i) strategy-forcing versus the \emph{cross-model floor} (strategy is significantly higher for the three non-reasoning models and statistically indistinguishable for Kimi-K2-Thinking, $p{=}0.84$), and (ii) strategy-forcing versus \emph{prompt} variation (significant for Sonnet, DeepSeek, and Kimi). The strategy-versus-\emph{temperature} gap is consistent in sign everywhere but, pooled, reaches significance only for the reasoning model. Per benchmark it is significant on the large MATH-500 split (Qwen3-235B $p{=}0.003$, Kimi $p{<}0.001$) and underpowered on AIME ($n{=}30$). Across all $48$ cells, ensemble gain falls with $\bar\rho$ ($p{=}10^{-4}$; Appendix~\ref{app:causal}), an association that does not rest on any single pairwise test.

\begin{table}[ht]
\caption{\textbf{Bootstrap significance of the correlation hierarchy} (pooled over MATH-500, AIME-2024, and GPQA, with $10{,}000$ resamples). For each reasoner we report the mean $\rho$ and its 95\% CI per diversity source, and the signed difference of strategy-forcing minus that source with a two-sided bootstrap $p$ (bold $p{<}0.05$). Negative $\Delta$ means strategy-forcing decorrelates \emph{more} than the source. The cross-model comparison is the key one: strategy-forcing sits significantly above the cross-model floor for the three non-reasoning models, and \emph{matches} it for the reasoning model (Kimi, $p{=}0.84$).}
\label{tab:sig}
\centering\small
\setlength{\tabcolsep}{4.5pt}
\begin{tabular}{llcccc}
\toprule
& & \multicolumn{3}{c}{Mean $\rho$ (95\% CI)} & Strategy $-$ source \\
\cmidrule(lr){3-5}
Reasoner & Source & $\bar\rho$ & CI low & CI high & $\Delta$ ($p$) \\
\midrule
\multirow{4}{*}{Sonnet 4.6}
 & Temperature      & 0.69 & 0.60 & 0.76 & $-0.08$ ($0.15$) \\
 & Prompt variation & 0.71 & 0.65 & 0.78 & $-0.11$ ($\mathbf{0.03}$) \\
 & Strategy (ours)  & 0.60 & 0.52 & 0.68 & --- \\
 & Cross-model      & 0.43 & 0.36 & 0.49 & $+0.17$ ($\mathbf{0.002}$) \\
\midrule
\multirow{4}{*}{Qwen3-235B}
 & Temperature      & 0.77 & 0.72 & 0.83 & $-0.07$ ($0.09$) \\
 & Prompt variation & 0.73 & 0.65 & 0.79 & $-0.03$ ($0.61$) \\
 & Strategy (ours)  & 0.70 & 0.64 & 0.76 & --- \\
 & Cross-model      & 0.45 & 0.38 & 0.51 & $+0.26$ ($\mathbf{<0.001}$) \\
\midrule
\multirow{4}{*}{DeepSeek V3.2}
 & Temperature      & 0.63 & 0.56 & 0.70 & $-0.07$ ($0.19$) \\
 & Prompt variation & 0.66 & 0.59 & 0.72 & $-0.09$ ($0.05$) \\
 & Strategy (ours)  & 0.57 & 0.49 & 0.63 & --- \\
 & Cross-model      & 0.45 & 0.38 & 0.51 & $+0.12$ ($\mathbf{0.02}$) \\
\midrule
\multirow{4}{*}{Kimi-K2-Thinking}
 & Temperature      & 0.57 & 0.50 & 0.65 & $-0.14$ ($\mathbf{0.009}$) \\
 & Prompt variation & 0.61 & 0.54 & 0.68 & $-0.17$ ($\mathbf{<0.001}$) \\
 & Strategy (ours)  & 0.44 & 0.36 & 0.50 & --- \\
 & Cross-model      & 0.45 & 0.38 & 0.51 & $-0.01$ ($0.84$) \\
\bottomrule
\end{tabular}
\end{table}

\section{Additional Results}
\label{app:additional}

\paragraph{Full accuracy table (all three reasoners).}
Table~\ref{tab:accuracy_full} reports the accuracy comparison across all three reasoners (Claude Sonnet 4.6, Qwen3-235B, DeepSeek V3.2). The pattern in the body holds broadly on the strong instruction-follower (Claude Sonnet 4.6), where OMMM matches or exceeds the compute-matched single-model baselines on most cells. On the two weaker instruction-followers it is more mixed: on the small AIME sets, majority-vote OMMM trails self-consistency or Self-Contrast for Qwen3-235B (AIME-2024 $36.7$ vs.\ Self-Contrast $46.7$) and DeepSeek (AIME-2024 $63.3$ vs.\ self-consistency $70.0$). We attribute this to two compounding factors. First, forcing a contrived strategy can lower an individual attempt's accuracy when the model follows the constraint only partially, exactly the compliance dependence of Appendix~\ref{app:compliance}, and the reason the clean wins concentrate on the high-compliance model. Second, and more importantly, these are precisely the cells where OMMM's \emph{coverage} most exceeds its vote accuracy (DeepSeek AIME-2024: $83.3\%$ coverage vs.\ $63.3\%$ vote; Qwen GPQA: $41.4\%$ vs.\ $27.8\%$): the decorrelated strategies do solve these problems, but plain majority vote, which weights every strategy equally, discards the solutions. This points to an aggregation limitation. We probed whether a label-free aggregator could close it (Appendix~\ref{app:aggregation}): a reliability-weighted vote, with per-strategy weights estimated by leave-one-out over problems, helps on some cells (e.g.\ DeepSeek AIME-2025 $+10$ points, HumanEval $+2$) but is neutral-to-harmful on others, for a mean change of only $+0.2$ points. Equal-weight majority is a strong baseline, and reliably converting coverage into accuracy appears to require a verifier or held-out labels, which we leave to future work. Finally, the AIME deltas are computed on only $30$ problems (a $6.7$-point gap is two problems) and are not statistically significant under the paired bootstrap of Appendix~\ref{app:significance}.

\begin{table}[ht]
\caption{\textbf{Full accuracy ($\%$) at matched compute} across three reasoners. $\dagger$ marks methods that spend more than $K{=}5$ generations.}
\label{tab:accuracy_full}
\centering\footnotesize
\setlength{\tabcolsep}{5pt}
\begin{tabular}{lcccccc}
\toprule
Method & MATH & AIME-24 & AIME-25 & GPQA & HEval & ARC \\
\midrule
\multicolumn{7}{l}{\emph{Qwen3-235B}} \\
Self-Consistency (5) & 91.0 & 33.3 & 33.3 & 31.3 & 93.3 & 97.4 \\
Self-Consistency (8)$^\dagger$ & 91.6 & 30.0 & 33.3 & 30.3 & 92.7 & 97.6 \\
DiVeRSe-prompts (5) & 90.8 & 30.0 & 30.0 & 27.0 & 95.7 & 97.7 \\
Self-Contrast & 93.6 & 46.7 & 40.0 & 28.3 & 94.5 & 97.4 \\
Self-Correction$^\dagger$ & 95.2 & 46.7 & 40.0 & 31.3 & 96.3 & 96.9 \\
Self-Correction-multi$^\dagger$ & 97.0 & 73.3 & 60.0 & 33.3 & 96.3 & 96.7 \\
Multi-Agent Debate$^\dagger$ & 97.6 & 83.3 & 63.3 & 33.3 & 95.7 & 97.0 \\
\textbf{OMMM (ours)} & 94.2 & 36.7 & 33.3 & 27.8 & 94.5 & 97.7 \\
\textbf{OMMM-weighted} & 92.6 & 36.7 & 33.3 & 28.8 & 94.5 & 97.7 \\
\midrule
\multicolumn{7}{l}{\emph{Sonnet 4.6}} \\
Self-Consistency (5) & 95.6 & 86.7 & 60.0 & 34.5 & 98.2 & 97.3 \\
Self-Consistency (8)$^\dagger$ & 96.0 & 86.7 & 60.0 & 36.0 & 99.4 & 97.5 \\
DiVeRSe-prompts (5) & 96.8 & 86.7 & 66.7 & 36.0 & 97.6 & 97.8 \\
Self-Contrast & 96.2 & 86.7 & 63.3 & 30.3 & 97.6 & 97.8 \\
Self-Correction$^\dagger$ & 96.4 & 86.7 & 70.0 & 34.0 & 98.8 & 97.5 \\
Self-Correction-multi$^\dagger$ & 97.0 & 93.3 & 70.0 & 33.0 & 98.8 & 98.1 \\
Multi-Agent Debate$^\dagger$ & 98.2 & 93.3 & 83.3 & 36.0 & 99.4 & 97.8 \\
\textbf{OMMM (ours)} & 95.8 & 86.7 & 70.0 & 35.9 & 98.2 & 97.5 \\
\textbf{OMMM-weighted} & 95.8 & 86.7 & 70.0 & 35.9 & 98.2 & 97.5 \\
\midrule
\multicolumn{7}{l}{\emph{DeepSeek V3.2}} \\
Self-Consistency (5) & 95.0 & 70.0 & 60.0 & 30.4 & 94.5 & 97.1 \\
Self-Consistency (8)$^\dagger$ & 96.0 & 70.0 & 56.7 & 26.8 & 96.3 & 97.4 \\
DiVeRSe-prompts (5) & 95.8 & 66.7 & 56.7 & 31.8 & 95.7 & 97.3 \\
Self-Contrast & 93.2 & 76.7 & 63.3 & 26.0 & 95.1 & 97.4 \\
Self-Correction$^\dagger$ & 94.2 & 73.3 & 70.0 & 30.8 & 94.5 & 97.4 \\
Self-Correction-multi$^\dagger$ & 95.2 & 80.0 & 80.0 & 31.3 & 93.9 & 97.3 \\
Multi-Agent Debate$^\dagger$ & 95.0 & 80.0 & 73.3 & 32.3 & 97.6 & 97.0 \\
\textbf{OMMM (ours)} & 95.6 & 63.3 & 53.3 & 34.2 & 95.1 & 97.4 \\
\textbf{OMMM-weighted} & 95.2 & 63.3 & 53.3 & 34.3 & 95.1 & 97.4 \\
\midrule
\multicolumn{7}{l}{\emph{Multi-model (5 separate deployments)}} \\
Cross-model vote (5)$^\ddagger$ & 96.8 & 66.7 & 60.0 & 31.3 & 98.8 & 98.0 \\
\bottomrule
\end{tabular}
\end{table}

\paragraph{Expected Calibration Error.}
Table~\ref{tab:ece} reports the full ECE comparison behind the calibration claim of \S\ref{sec:res-conf}: cross-strategy agreement versus the self-consistency winning-answer vote frequency, across all models and benchmarks. Agreement is better calibrated than vote frequency on GPQA for all three models, but not on every AIME or MATH cell (e.g.\ Sonnet AIME-2024: $0.230$ vs.\ $0.113$). At a $30$K-token cap (Appendix~\ref{app:fullbudget-ommm}), agreement has lower ECE on GPQA and MATH-500 for all three models and higher ECE on AIME-2024; on AIME-2025 it is higher for Sonnet and lower for Qwen and DeepSeek (Table~\ref{tab:ece-full}).

\begin{table}[ht]
\caption{\textbf{Expected Calibration Error} (lower is better): cross-strategy agreement vs.\ self-consistency vote frequency. Best per row in \textbf{bold}. Agreement wins decisively on the hard GPQA benchmark.}
\label{tab:ece}
\centering\small
\begin{tabular}{llcc}
\toprule
Model & Bench & Agreement (ours) & Vote-freq. \\
\midrule
\multirow{3}{*}{Qwen3-235B} & MATH & 0.082 & \textbf{0.046} \\
 & AIME-24 & \textbf{0.147} & 0.180 \\
 & GPQA & \textbf{0.133} & 0.260 \\
\cmidrule(lr){1-4}
\multirow{3}{*}{Sonnet 4.6} & MATH & 0.028 & \textbf{0.023} \\
 & AIME-24 & 0.230 & \textbf{0.113} \\
 & GPQA & \textbf{0.212} & 0.359 \\
\cmidrule(lr){1-4}
\multirow{3}{*}{DeepSeek V3.2} & MATH & 0.074 & \textbf{0.046} \\
 & AIME-24 & 0.107 & 0.107 \\
 & GPQA & \textbf{0.132} & 0.255 \\
\bottomrule
\end{tabular}
\end{table}

\begin{figure}[ht]
\centering
\includegraphics[width=01.0\linewidth]{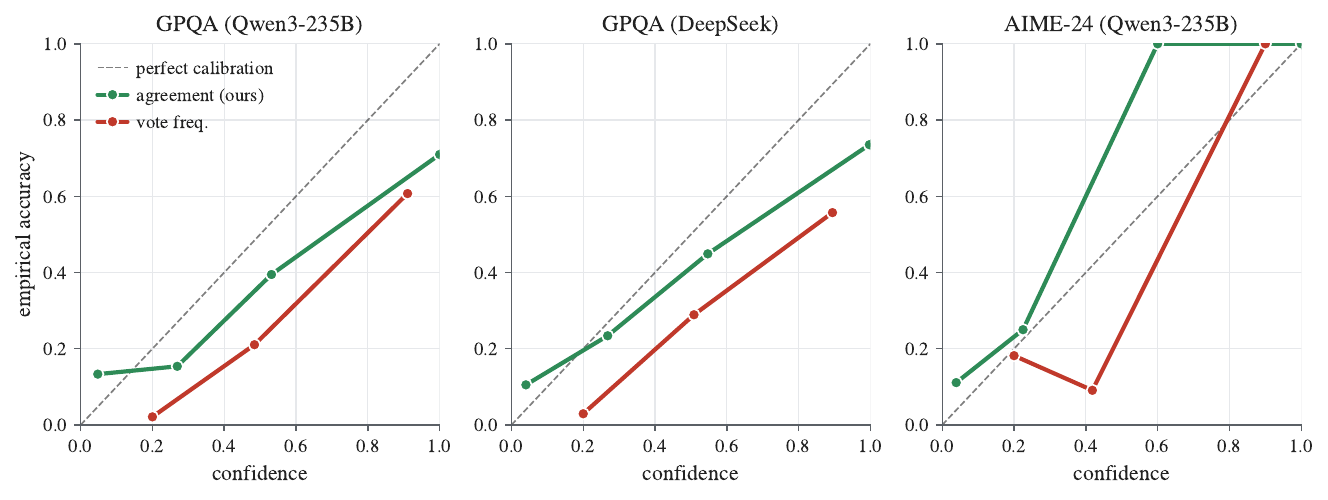}
\caption{\textbf{Reliability curves} for cross-strategy agreement (green) vs.\ self-consistency vote frequency (red). Agreement tracks the diagonal more closely on the hard benchmarks.}
\label{fig:calibration_app}
\end{figure}

\paragraph{Reliability curves.}
Figure~\ref{fig:calibration_app} shows the reliability curves behind the Expected Calibration Error of Table~\ref{tab:ece}. The shape of the gap is informative: on the hard benchmarks self-consistency vote frequency sits \emph{below} the diagonal: it is systematically \emph{over}-confident, assigning high vote shares to answers that are often wrong, because correlated samples pile onto the same plausible-but-incorrect answer and manufacture a large majority. Cross-strategy agreement tracks the diagonal far more closely: when decorrelated strategies nonetheless converge, that convergence is rarely spurious, so a given agreement level corresponds to roughly the empirical accuracy it should. The two signals are comparably, and trivially, calibrated on the near-saturated benchmarks, where almost every answer is correct and any confidence signal appears well-calibrated. Agreement's advantage is concentrated exactly where a confidence estimate is actually consulted, namely the hard problems on which the model is frequently wrong.

\begin{figure}[ht]
\centering
\includegraphics[width=01.0\linewidth]{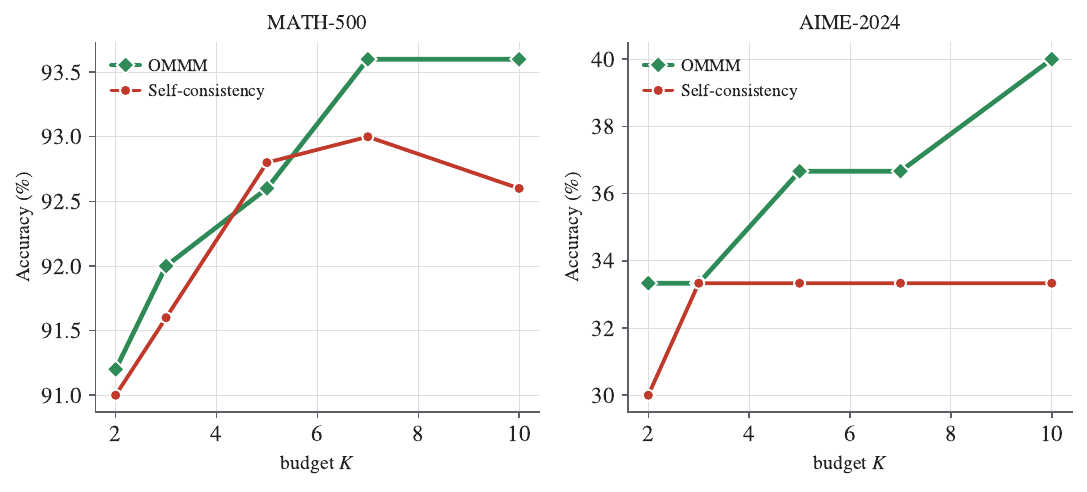}
\caption{\textbf{Accuracy vs.\ budget $K$}, OMMM vs.\ self-consistency.}
\label{fig:scaling_app}
\end{figure}

\paragraph{Scaling on both benchmarks.}
Figure~\ref{fig:scaling_app} plots accuracy against the generation budget $K$ for OMMM and self-consistency, and the two benchmarks exhibit complementary regimes. On the saturated MATH-500 the curves are nearly coincident: when individual accuracy already exceeds $90\%$ there is little error mass to decorrelate, the ambiguity term is small, and how the budget is \emph{allocated} barely matters, exactly what the coverage-under-correlation model predicts when $p$ is near $1$. On AIME-2024, where error mass is abundant, the allocation dominates: OMMM leads self-consistency at every budget and the gap \emph{widens} with $K$ ($+3$ points at $K{=}2$, $+7$ at $K{=}10$), because each additional \emph{strategy} contributes a more nearly independent attempt whereas each additional \emph{sample} is largely redundant with the ones already drawn. The practical reading is that strategy diversification helps precisely where test-time compute is otherwise wasted, namely on hard problems with headroom, and neither helps nor hurts where the benchmark is already solved.

\paragraph{Does OMMM work for smaller models?}
Table~\ref{tab:model-size} runs OMMM and self-consistency across a Qwen size ladder. The pattern is governed by two competing forces. On MATH, where all three models are strong ($\geq 89\%$), there is little error mass to decorrelate and the two methods are essentially tied across the ladder. OMMM's small edge appears only at the top (235B: $94.2$ vs.\ $91.0$), where high compliance (Appendix~\ref{app:compliance}) makes the forced computations genuinely distinct. On GPQA, which has ample error mass at every scale, OMMM helps the \emph{smaller} models most (32B: $26.3$ vs.\ $20.7$; Next-80B: $29.3$ vs.\ $26.8$) and slightly trails self-consistency only on the 235B cell ($27.8$ vs.\ $31.3$). This lone dip is \emph{not} a failure of the mechanism: 235B is the most compliant model (Table~\ref{tab:compliance}), so the strategies do diverge, and OMMM's GPQA coverage reaches $41.4\%$ while its vote returns only $27.8\%$ (Appendix~\ref{app:additional}). The decorrelated strategies solve the problems, but the equal-weight vote, competing here against self-consistency's stronger default-mode samples, simply fails to extract them. The bottleneck is again aggregation, with the diversity intact. More broadly, the ensemble benefit is set by the interaction of two quantities beyond model size alone: there must be (i) enough error mass for decorrelation to matter and (ii) enough instruction-following for the strategies to actually diverge. Small models can satisfy (i) but partially fail (ii), since the $89.3\%$ compliance and $59.4\%$ \emph{backward}-strategy rate of Qwen3-32B (Table~\ref{tab:compliance}) mean some of its ``strategies'' collapse back to the default computation, capping the achievable decorrelation. We therefore frame OMMM as a method whose ceiling \emph{rises} with instruction-following, and whose floor is self-consistency: it does not underperform plain sampling by a meaningful margin even where compliance is weak.

\begin{table}[ht]
\caption{\textbf{Model-size ladder} (OMMM vs.\ self-consistency at $K{=}5$). The benefit varies by benchmark and is not monotone in model size (e.g.\ GPQA).}
\label{tab:model-size}
\centering\small
\begin{tabular}{lcc}
\toprule
Model & OMMM & Self-Cons.\ (5) \\
\midrule
\multicolumn{3}{l}{\emph{MATH}} \\
Qwen3-32B & 89.6 & 90.4 \\
Qwen3-Next-80B & 94.1 & 94.2 \\
Qwen3-235B & 94.2 & 91.0 \\
\multicolumn{3}{l}{\emph{GPQA}} \\
Qwen3-32B & 26.3 & 20.7 \\
Qwen3-Next-80B & 29.3 & 26.8 \\
Qwen3-235B & 27.8 & 31.3 \\
\bottomrule
\end{tabular}
\end{table}

\paragraph{When does OMMM not help?}
Collecting the regularities above, the gain is governed by three conditions, all
of which must hold. \textbf{(i) Error mass.} The benchmark must be far enough from
saturation that errors remain to decorrelate. On MATH-500, where per-attempt
accuracy already exceeds $90\%$, the ambiguity term is small and OMMM and
self-consistency essentially coincide (Table~\ref{tab:model-size},
Figure~\ref{fig:scaling_app}). \textbf{(ii) Compliance.} The model must follow the
strategy constraints. Below roughly $90\%$ compliance some strategies revert to
the default computation and recover the high correlation of temperature sampling
(Appendix~\ref{app:compliance}), which is why the clean wins concentrate on the
strong instruction-followers. \textbf{(iii) A decomposable problem.} Where a single
necessary insight gates the solution, forcing alternative paths cannot manufacture
an independent route to it, and decorrelation has nothing to act on. A further
caveat is \emph{aggregation}: even when all three hold, plain majority vote can
leave coverage on the table (Appendices~\ref{app:additional},~\ref{app:aggregation}),
so the realized accuracy is a lower bound on what the decorrelated attempts
contain. In the regime where the three conditions are met, hard but decomposable
benchmarks on instruction-following models, OMMM delivers its largest gains. Where
they fail, its floor is self-consistency, which it does not underperform by a
meaningful margin.

\section{Ablations}
\label{app:ablations}

Two ablations isolate the source of the diversity effect: the explicit constraint
(constraint strength) and its allocation across distinct strategies (allocation).

\paragraph{Constraint strength.}
Table~\ref{tab:abl-constraint} varies the constraint strength: full \texttt{MUST}/ \texttt{MUST NOT} prompts vs.\ soft (``try to use\ldots'') vs.\ none (``think differently''). Stronger forcing consistently \emph{decorrelates} the strategies further (lower cross-strategy agreement: GPQA $21.5$ full vs.\ $25.0$ none) but does not raise coverage (AIME-24: $40.0$ full vs.\ $43.3$ none). Stronger constraints thus increase output diversity in this ablation but do not by themselves produce more correct answers. The downstream accuracy effect is within noise at these sample sizes, so we frame forcing as a \emph{diversity} lever whose accuracy payoff is realized through aggregation and the confidence signal, and not as a direct accuracy boost.

\begin{table}[ht]
\caption{\textbf{Constraint-strength ablation} (Qwen3-235B). Stronger forcing increases diversity (lower cross-strategy agreement) but does not raise coverage.}
\label{tab:abl-constraint}
\centering\small
\begin{tabular}{llccc}
\toprule
Bench & Constraint & Acc. & Agreement & Coverage@5 \\
\midrule
\multirow{3}{*}{AIME-24} & Full (MUST/MUST NOT) & 36.7 & 26.7 & 40.0 \\
 & Soft (``try to'') & 33.3 & 31.0 & 36.7 \\
 & None (``think differently'') & 40.0 & 37.3 & 43.3 \\
\cmidrule(lr){1-5}
\multirow{3}{*}{GPQA} & Full (MUST/MUST NOT) & 28.8 & 21.5 & 41.4 \\
 & Soft (``try to'') & 28.3 & 25.1 & 42.4 \\
 & None (``think differently'') & 27.8 & 24.9 & 44.9 \\
\bottomrule
\end{tabular}
\end{table}

\paragraph{Allocation.}
Table~\ref{tab:abl-alloc} compares allocating a fixed budget as five distinct strategies vs.\ five samples of one strategy vs.\ a mix. Five distinct strategies yield higher coverage than five samples of a single strategy at the same cost, the allocation-level statement of the correlation result.

\begin{table}[ht]
\caption{\textbf{Allocation ablation} (Qwen3-235B, AIME-24). Distinct strategies cover more problems than repeated samples of one strategy at matched budget.}
\label{tab:abl-alloc}
\centering\small
\begin{tabular}{lcc}
\toprule
Allocation & Acc. & Coverage@5 \\
\midrule
5 strategies $\times$1 & 36.7 & 40.0 \\
1 strategy $\times$5 & 36.7 & 36.7 \\
3 strategies $\times$2 & 36.7 & 43.3 \\
\bottomrule
\end{tabular}
\end{table}

\section{Does the Specific Strategy Set Matter?}
\label{app:altset}

The canonical strategies (algebraic, geometric, backward, inductive, analogical
for math) are one reasonable choice among many. If decorrelation came from these
particular five, and not from structural diversity \emph{per se}, the method
would be a brittle artifact of prompt engineering. We test this directly by
re-running strategy-forcing with a completely \emph{disjoint} $K{=}5$ set on the
two hard benchmarks (Claude Sonnet 4.6): for math, \{estimation, case-analysis,
symmetry, constraint-satisfaction, metacognitive\}, and for science, \{estimation,
conservation, mechanism, symmetry, reference-values\}. No strategy is shared with
the canonical set.

Table~\ref{tab:altset} shows the two sets decorrelate almost identically. On GPQA
the mean error correlation is $\bar\rho{=}0.68$ for both sets (within noise), and
on AIME-2024 the alternative set decorrelates slightly \emph{more}
($0.43$ vs.\ $0.51$). Coverage and per-attempt accuracy track each other closely,
and compliance stays high for both ($\geq 92\%$). The decorrelation is therefore a
property of forcing structurally distinct computations, independent of the specific
strategy names: any set of genuinely different reasoning modes, followed by the
model, yields the same effect. This is what the ensemble view predicts: what
matters is that the members compute differently, irrespective of which differences they
realize.

\begin{table}[ht]
\caption{\textbf{Strategy-set sensitivity} (Claude Sonnet 4.6, $K{=}5$). A disjoint alternative strategy set decorrelates as well as the canonical set on both hard benchmarks, so the effect is structural diversity itself and does not depend on the
specific strategies. $\bar\rho$ lower is better, with Coverage@5 and Compliance in
$\%$.}
\label{tab:altset}
\centering\small
\begin{tabular}{llcccc}
\toprule
Benchmark & Strategy set & $\bar\rho$ & $K_{\mathrm{eff}}$ & Coverage@5 & Compliance \\
\midrule
\multirow{2}{*}{AIME-2024}
 & Canonical    & 0.51 & 1.64 & 90.0 & 100.0 \\
 & Alternative  & 0.43 & 1.85 & 100.0 & 95.3 \\
\cmidrule(lr){1-6}
\multirow{2}{*}{GPQA}
 & Canonical    & 0.69 & 1.33 & 47.5 & 88.9 \\
 & Alternative  & 0.68 & 1.34 & 49.5 & 92.0 \\
\bottomrule
\end{tabular}
\end{table}

\section{Is the Cross-Model Floor an Artifact of Weak Models?}
\label{app:matched}

Our cross-model condition draws one attempt each from five deployments of varying
strength (individual accuracy $50.9$--$76.9\%$ pooled over MATH-500, AIME-2024, and
GPQA). A natural worry is that its low correlation, and thus the ``floor'' OMMM is
measured against, is manufactured by \emph{quality dilution}: mixing in weaker
models trivially decorrelates errors because the weak models fail on different,
easier problems. If so, the cross-model floor would be an unfair reference. We test
this by recomputing the cross-model metrics using only the \emph{strongest three}
deployments (Claude Sonnet 4.6, Kimi-K2.5, and DeepSeek V3.2, the three highest
individual accuracies), which removes the two weakest models entirely.

Table~\ref{tab:matched} shows the decorrelation is \emph{not} an artifact. The
strongest-three ensemble has essentially the same mean error correlation as the
full five ($\bar\rho{=}0.42$ vs.\ $0.43$): dropping the weak models raises the
ensemble's individual accuracy ($47.9\to56.3\%$) without raising its correlation,
confirming that cross-architecture diversity, and not quality spread, is what
decorrelates. The comparison to OMMM is therefore fair, and at matched ensemble
size ($k{=}3$) OMMM still leads: it attains higher coverage ($76.0$ vs.\ $72.0\%$)
from a \emph{single} model while keeping markedly higher per-attempt accuracy
($65.7$ vs.\ $56.3\%$). Strategy-forcing thus matches a strong-model cross-model
ensemble's decorrelation without paying either its multi-deployment cost or its
residual quality gap.

\begin{table}[ht]
\caption{\textbf{Matched-quality cross-model reference} (Claude Sonnet 4.6 as the OMMM reasoner, pooled over MATH-500, AIME-2024, and GPQA). Restricting the cross-model ensemble to its three strongest deployments leaves its correlation unchanged
($\bar\rho{=}0.42$ vs.\ $0.43$), so the low cross-model floor reflects genuine architectural diversity and is free of weak-model dilution. At matched ensemble size ($k{=}3$), single-model OMMM still attains higher coverage and substantially higher per-attempt accuracy. (OMMM's $\bar\rho$ is a within-model quantity reported in
Table~\ref{tab:correlation}, so here we compare coverage and individual accuracy at matched $k$.)}
\label{tab:matched}
\centering\small
\begin{tabular}{llcccc}
\toprule
Source & $k$ & $\bar\rho$ & $K_{\mathrm{eff}}$ & Coverage@$k$ & Indiv.\ acc. \\
\midrule
Cross-model (full five) & 5 & 0.43 & 1.84 & 72.6 & 47.9 \\
Cross-model (strongest three) & 3 & 0.42 & 1.63 & 72.0 & 56.3 \\
\textbf{OMMM / strategy-forcing} & 3 & --- & --- & \textbf{76.0} & \textbf{65.7} \\
\bottomrule
\end{tabular}
\end{table}

\section{\texorpdfstring{Expanded-cap experiments and adjudication}{Expanded-cap experiments and adjudication}}
\label{app:fullbudget-ommm}

\paragraph{Protocol.} We repeated the primary single-model comparisons for the three accuracy reasoners (Claude Sonnet~4.6, Qwen3-235B-A22B-Instruct-2507, DeepSeek-V3.2; none in thinking or extended-reasoning mode) with a $30$K-token output cap per generation instead of $4{,}096$. The Kimi-K2-Thinking reasoner column of Table~\ref{tab:correlation} was not re-run. The five-model reference uses the same five deployments as the main experiments (Sonnet~4.6, Qwen3-235B, DeepSeek-V3.2, Kimi-K2.5, Qwen3-Next-80B; one attempt each) and was measured again within each of the three runs, with its own bootstrap interval in each run; because the deployments are the same, its values are nearly identical across runs. GPQA-Diamond is evaluated in its multiple-choice form (letter match), a different setting from the open-ended GPQA results in the main text, so the two are not comparable. The temperature sweep uses one sample at each of $T\in\{0.2,0.4,0.6,0.8,1.0\}$, identically for all models and benchmarks. Correlation intervals use $1{,}000$ bootstrap resamples of problems within each benchmark, keeping each problem's five generations together. Stop reasons were not logged, and per-generation token counts were logged only for strategy generations; in the $290$-problem adjudication runs, $17$, $14$ and $2$ of the $1{,}450$ strategy generations (Sonnet, Qwen, DeepSeek) used $30$K or more total (input plus output) tokens. Because the output of a generation is at most its total, this bounds the number of outputs that reached the $30$K output cap; reaching the cap does not by itself establish truncation, and the statistic applies only to these runs. Reported token counts are measured per problem and include every call, including ideation, critique, judge and adjudication calls. The two caps differ mainly in how often generations reach the cap: on the $290$ competition-math problems, the total (input plus output) token count of a strategy generation reaches $4{,}096$ for $11$\%, $62$\% and $30$\% of generations (Sonnet, Qwen, DeepSeek), against $1.2$\%, $1.0$\% and $0.1$\% at $30$K; these are upper bounds on output-cap hits. We therefore evaluate aggregation, which depends on complete solutions, at the $30$K cap. The coverage bound of \S\ref{sec:theory} holds for any candidates with distinct per-problem success probabilities; whether a diversity source provides them is an empirical question, which these runs answer for reasoning strategies.

\begin{table}[ht]
\centering\small
\caption{Expanded cap: mean pairwise error correlation over MATH-500, AIME-2024 and GPQA-MC with $95\%$ bootstrap intervals (problems resampled within each benchmark). The five-model reference is measured separately in each run with the same five deployments.}
\label{tab:corr-full}
\begin{tabular}{@{}lccc@{}}
\toprule
Diversity source & Sonnet 4.6 & Qwen3-235B & DeepSeek-V3.2 \\
\midrule
i.i.d., $T{=}0.7$ & $0.67$ [$0.58$, $0.75$] & $0.65$ [$0.54$, $0.73$] & $0.56$ [$0.45$, $0.64$] \\
i.i.d., $T{=}1.0$ & $0.59$ [$0.49$, $0.68$] & $0.61$ [$0.51$, $0.70$] & $0.58$ [$0.48$, $0.65$] \\
Temperature sweep & $0.62$ [$0.52$, $0.71$] & $0.66$ [$0.56$, $0.74$] & $0.58$ [$0.47$, $0.66$] \\
Prompt rephrasing & $0.68$ [$0.61$, $0.75$] & $0.64$ [$0.54$, $0.72$] & $0.58$ [$0.48$, $0.66$] \\
Strategy forcing & $0.51$ [$0.44$, $0.62$] & $0.57$ [$0.47$, $0.65$] & $0.61$ [$0.52$, $0.69$] \\
\midrule
Five-model reference & $0.46$ [$0.37$, $0.55$] & $0.46$ [$0.35$, $0.54$] & $0.46$ [$0.36$, $0.55$] \\
\bottomrule
\end{tabular}
\end{table}

Strategy forcing has the lowest single-model point estimate for Sonnet and Qwen but not for DeepSeek; the intervals overlap, and we make no significance claim from these point estimates. For Sonnet it closes about two thirds of the gap between the temperature sweep and the five-model reference ($0.62\to0.51$ vs.\ $0.46$). Wrong-answer collisions remain frequent for every single-model source (Table~\ref{tab:collide-full}), so counting votes cannot fully use this diversity; this motivates the adjudication experiment below, which evaluates the candidate solutions rather than counting their answers.

\begin{table}[ht]
\centering\scriptsize
\setlength{\tabcolsep}{3pt}
\caption{Expanded cap, per benchmark: mean individual accuracy / Coverage@5 (\%) / wrong-answer collisions (pairs of wrong attempts with the same answer, out of all pairs of wrong attempts; answers are compared with the evaluation's equivalence checker, symbolic for math and letter match for multiple choice).}
\label{tab:collide-full}
\begin{tabular}{@{}llccc@{}}
\toprule
Model & Source & AIME-2024 & GPQA-MC & MATH-500 \\
\midrule
Sonnet 4.6 & i.i.d., $T{=}0.7$ & $78.0$ / $90.0$ / $12/44$ & $78.8$ / $89.9$ / $259/306$ & $95.4$ / $97.6$ / $144/165$ \\
 & i.i.d., $T{=}1.0$ & $82.0$ / $96.7$ / $3/25$ & $79.1$ / $87.9$ / $248/306$ & $96.0$ / $98.0$ / $112/145$ \\
 & Temperature sweep & $83.3$ / $96.7$ / $8/25$ & $80.2$ / $89.4$ / $234/285$ & $95.6$ / $97.6$ / $137/160$ \\
 & Prompt rephrasing & $71.3$ / $83.3$ / $10/68$ & $78.7$ / $89.4$ / $231/310$ & $95.2$ / $98.0$ / $116/150$ \\
 & Strategy forcing & $83.3$ / $100.0$ / $5/18$ & $79.1$ / $89.9$ / $238/294$ & $95.1$ / $97.8$ / $146/162$ \\
 & Five models & $80.0$ / $93.3$ / $5/38$ & $78.3$ / $92.9$ / $179/252$ & $94.1$ / $99.0$ / $73/98$ \\
\midrule
Qwen3-235B & i.i.d., $T{=}0.7$ & $80.0$ / $90.0$ / $9/44$ & $78.4$ / $89.4$ / $251/310$ & $97.0$ / $98.6$ / $78/90$ \\
 & i.i.d., $T{=}1.0$ & $74.0$ / $86.7$ / $14/55$ & $77.9$ / $88.9$ / $263/322$ & $96.6$ / $98.6$ / $85/100$ \\
 & Temperature sweep & $79.3$ / $90.0$ / $15/47$ & $79.1$ / $91.4$ / $233/300$ & $96.8$ / $98.6$ / $84/97$ \\
 & Prompt rephrasing & $81.3$ / $93.3$ / $13/40$ & $77.3$ / $89.4$ / $262/319$ & $95.6$ / $98.0$ / $113/145$ \\
 & Strategy forcing & $76.7$ / $93.3$ / $19/44$ & $76.7$ / $89.9$ / $253/323$ & $96.7$ / $98.6$ / $74/92$ \\
 & Five models & $79.3$ / $93.3$ / $5/39$ & $78.3$ / $93.4$ / $179/253$ & $94.4$ / $99.0$ / $68/90$ \\
\midrule
DeepSeek-V3.2 & i.i.d., $T{=}0.7$ & $71.3$ / $86.7$ / $10/57$ & $78.2$ / $91.4$ / $197/295$ & $94.2$ / $98.0$ / $130/166$ \\
 & i.i.d., $T{=}1.0$ & $71.3$ / $86.7$ / $5/59$ & $77.8$ / $90.4$ / $198/303$ & $94.2$ / $98.0$ / $139/168$ \\
 & Temperature sweep & $74.7$ / $90.0$ / $6/49$ & $77.2$ / $88.9$ / $231/325$ & $94.6$ / $97.8$ / $133/156$ \\
 & Prompt rephrasing & $74.0$ / $90.0$ / $6/49$ & $76.3$ / $91.4$ / $241/321$ & $92.3$ / $97.2$ / $172/255$ \\
 & Strategy forcing & $72.0$ / $86.7$ / $7/58$ & $77.5$ / $88.4$ / $225/326$ & $93.2$ / $97.2$ / $156/212$ \\
 & Five models & $79.3$ / $93.3$ / $5/39$ & $78.3$ / $93.9$ / $174/248$ & $94.5$ / $98.8$ / $66/94$ \\
\bottomrule
\end{tabular}
\end{table}

\paragraph{Adjudication.} When the five candidates contain more than one distinct answer (answer equivalence as in \S\ref{sec:method}), one call to the same model receives the original problem and one candidate solution per distinct answer (the first candidate reaching that answer in a fixed order, strategy order for OMMM and sample order for SC-5, with no randomization; up to five distinct answers, ordered by vote count with ties broken by first occurrence; solutions longer than $8{,}500$ characters are truncated to their first $2{,}500$ and last $6{,}000$ characters). It is told how many attempts reached each answer but not which strategy produced it, and is asked to locate the error in each incorrect solution and give the final answer (temperature $0$, same output cap). When all five answers agree, no call is made, and if the adjudicator's answer cannot be parsed the majority answer is returned. We apply the same procedure, selection rule and input format to five self-consistency samples. The pooled OMMM $-$ SC-5 difference is the mean over all $870$ model--problem pairs, which gives each model and each problem equal weight (equivalently, the average of the three per-model differences); its interval uses $10{,}000$ bootstrap resamples of problems within each benchmark, keeping all three models and both methods of a problem together. Adjudication is invoked on $29.7$\% / $29.7$\% / $39.7$\% of problems for OMMM and $28.3$\% / $27.2$\% / $37.9$\% for SC-5 (Sonnet / Qwen / DeepSeek), with on average $2.6$--$3.0$ distinct answers when invoked. Problems: all of AIME 2024, AIME 2025 and HMMT February 2025, and a fixed seed-$0$ sample of $200$ OlympiadBench problems ($290$ in total); we use competition math because this is where the coverage--vote gap is large, while MATH-500 is near ceiling.

\paragraph{The candidate pool under a tight budget and a second aggregator.} At the $4{,}096$-token cap, on the same $290$ problems, OMMM's Coverage@5 exceeds that of five self-consistency samples by $+7.0$ points [$+4.7$, $+9.2$] pooled over the three models ($+1.0$ Sonnet, $+16.2$ Qwen3-235B, $+3.8$ DeepSeek-V3.2), against $+0.8$ at $30$K, where both pools are near $88\%$. A second training-free aggregator, cross-model agreement selection with jurors from model families that never generate in OMMM (Kimi-K2.5, gpt-oss-120b and GLM-5.3-Flash, one $30$K answer each), returns the pool answer most jurors agree with (ties to pool frequency) and is applied identically to both pools. At the $4$K cap it gives OMMM's candidates $+4.9$ points [$+2.7$, $+7.0$] over self-consistency's on AIME-2024/2025 and OlympiadBench. Because the jurors are applied identically to both pools, this comparison holds the selection step fixed and varies only the pool. Separating the two contributions on the same problems: the selection step alone adds $+1.7$ [$+0.6$, $+3.0$] over majority voting on self-consistency's pool; replacing that pool with OMMM's under the same selection adds $+4.9$ [$+2.7$, $+7.0$]; and together they give $+6.6$ [$+4.2$, $+8.9$] over self-consistency with majority voting. The selection step can only return a candidate that is in the pool: on every one of the $41$ problem--model pairs where it is correct with OMMM's pool but not with self-consistency's, self-consistency's pool contains no correct candidate, and on these problems OMMM's Coverage@5 exceeds self-consistency's by the same $+4.9$ points. The selection step also helps OMMM's pool more than self-consistency's ($+5.3$ vs.\ $+1.7$; difference $+3.6$ [$+1.7$, $+5.5$]), because OMMM's pool more often contains a correct answer for it to find.

\begin{table}[ht]
\centering\small
\caption{Adjudication decomposition (\%). Coverage = at least one of five correct. Tokens per problem include the adjudication call.}
\label{tab:adjudication}
\begin{adjustbox}{max width=\linewidth}
\begin{tabular}{@{}lcccccccc@{}}
\toprule
 & \multicolumn{3}{c}{SC-5} & \multicolumn{3}{c}{OMMM} & OMMM $-$ SC-5 & Tokens \\
Model & Cov. & Vote & Adj. & Cov. & Vote & Adj. & (adjudicated) & (SC / OMMM) \\
\midrule
Sonnet 4.6 & $91.4$ & $83.8$ & $85.9$ & $91.0$ & $81.7$ & $\mathbf{87.9}$ & $+2.1$ [$-1.0$, $+5.2$] & $9.3$K / $11.9$K \\
Qwen3-235B & $85.9$ & $81.7$ & $81.7$ & $87.9$ & $82.1$ & $\mathbf{85.2}$ & $+3.4$ [$+0.7$, $+6.6$] & $32.9$K / $34.7$K \\
DeepSeek-V3.2 & $86.2$ & $79.0$ & $79.7$ & $86.9$ & $78.3$ & $\mathbf{82.1}$ & $+2.4$ [$-1.4$, $+6.2$] & $19.2$K / $19.8$K \\
\midrule
Pooled & & & & & & & $+2.6$ [$+0.7$, $+4.7$] & \\
\bottomrule
\end{tabular}
\end{adjustbox}
\end{table}

Majority vote clusters equivalent answers and breaks ties by first occurrence. At similar coverage, adjudication adds $+3.1$ to $+6.2$ points to OMMM's vote but $0$ to $+2.1$ to self-consistency's. The pooled interval is a paired percentile bootstrap ($10$K resamples) that resamples problems within each benchmark and keeps all three models' results for a problem together, so each of the $290$ problems is weighted equally; the per-model intervals for Sonnet and DeepSeek include zero.

\paragraph{Baselines at the expanded cap} (AIME-2024 / AIME-2025 / GPQA-MC; accuracy, with tokens per problem in parentheses). Sonnet~4.6: OMMM (vote) $86.7$ / $70.0$ / $81.3$ ($9.4$K / $14.8$K / $7.1$K); SC-5 $86.7$ / $70.0$ / $80.8$ ($7.6$K / $8.5$K / $7.1$K); DIV-SE~\citep{naik2023diverse} with per-problem approach ideation, five solves and a vote $93.3$ / $63.3$ / $80.3$ ($8.3$K / $9.2$K / $7.8$K); Self-Contrast $83.3$ / $63.3$ / $81.3$ ($12.9$K / $14.6$K / $10.7$K); debate ($19.1$K / $21.2$K / $17.5$K). Qwen3-235B: OMMM $83.3$ / $76.7$ / $77.8$ ($36.9$K / $41.1$K / $24.7$K); Self-Contrast $66.7$ / $60.0$ / $74.7$ ($35.1$K / $38.1$K / $26.1$K); debate ($70.6$K / $75.0$K / $54.7$K). DeepSeek-V3.2 tokens: OMMM ($18.1$K / $20.2$K / $11.4$K); debate ($35.8$K / $42.9$K / $23.4$K). These accuracy-run tokens are per problem on the three benchmarks above and differ from the adjudication-set tokens of Table~\ref{tab:adjudication}. Pooled over problems, debate uses $2.1$--$2.2\times$ OMMM's measured tokens for the three models ($1.4$--$2.5\times$ per benchmark). DIV-SE and OMMM use different numbers of tokens, so their comparison is not compute-matched; on the $30$-problem AIME sets their differences amount to two problems.

\begin{table}[ht]
\centering\small
\caption{Expanded cap: expected calibration error of cross-strategy agreement versus SC-5 vote frequency (lower is better).}
\label{tab:ece-full}
\begin{adjustbox}{max width=\linewidth}
\begin{tabular}{@{}lcccccccc@{}}
\toprule
 & \multicolumn{2}{c}{AIME-2024} & \multicolumn{2}{c}{AIME-2025} & \multicolumn{2}{c}{GPQA-MC} & \multicolumn{2}{c}{MATH-500} \\
Model & Agree. & Vote & Agree. & Vote & Agree. & Vote & Agree. & Vote \\
\midrule
Sonnet 4.6 & $0.130$ & $0.060$ & $0.203$ & $0.087$ & $0.104$ & $0.114$ & $0.036$ & $0.064$ \\
Qwen3-235B & $0.200$ & $0.120$ & $0.137$ & $0.147$ & $0.098$ & $0.106$ & $0.030$ & $0.228$ \\
DeepSeek-V3.2 & $0.137$ & $0.073$ & $0.130$ & $0.147$ & $0.093$ & $0.099$ & $0.057$ & $0.158$ \\
\bottomrule
\end{tabular}
\end{adjustbox}
\end{table}

\section{Can a Better Aggregator Close the Coverage Gap?}
\label{app:aggregation}

Across our experiments, OMMM's Coverage@5 exceeds its majority-vote accuracy, sometimes by a wide margin (Table~\ref{tab:accuracy}, and the losing cells discussed in Appendix~\ref{app:additional}). A natural question is whether a smarter, \emph{label-free} aggregator can convert that headroom into accuracy without the trained verifier that OMMM is designed to avoid. We test the most natural candidate: a \emph{reliability-weighted} vote that weights each strategy's answer by that strategy's accuracy, in place of weighting all strategies equally. To keep the test label-safe, the weights applied to a problem are estimated by leave-one-out over the remaining problems (the problem's own outcome never informs its own aggregation), so no per-problem test label is used and no hyperparameter is tuned on the evaluation set.

Table~\ref{tab:aggregation} reports the result, which is negative. Reliability weighting helps on a few cells where one strategy is clearly stronger and the benchmark is large enough to estimate that reliably (DeepSeek AIME-2025 $+10.0$, HumanEval $+1.9$, and Qwen GPQA $+2.0$), but it is neutral or slightly harmful on others: most notably it \emph{worsens} the very small AIME-2024 split for Qwen3-235B ($-6.7$), where $30$ problems are too few to estimate per-strategy reliability without adding variance. The mean change over all $18$ cells is only $+0.2$ points. Equal-weight majority is therefore a strong baseline among weighting schemes. Same-model adjudication over one solution per distinct answer (Appendix~\ref{app:fullbudget-ommm}) is a label-free alternative that does recover part of this gap.

\begin{table}[ht]
\caption{\textbf{Reliability-weighted vote vs.\ plain majority} (\%, selected cells, with full results in the released configurations). Weights are per-strategy accuracies estimated leave-one-out over problems, so no test label is used. Coverage (the oracle upper bound) is shown for reference. Reliability weighting helps where one strategy dominates on a large benchmark but adds variance on the small AIME splits, and the mean change across all $18$ (model, benchmark) cells is $+0.2$ points. Equal-weight majority is difficult to surpass without a verifier or held-out labels.}
\label{tab:aggregation}
\centering\small
\begin{tabular}{llccc}
\toprule
Model & Bench & Majority & Reliability-wt.\ & Coverage \\
\midrule
\multirow{3}{*}{Qwen3-235B} & AIME-24 & 36.7 & 30.0 & 40.0 \\
 & GPQA & 27.8 & 29.8 & 41.4 \\
 & MATH & 94.2 & 93.8 & 96.2 \\
\cmidrule(lr){1-5}
\multirow{3}{*}{Sonnet 4.6} & AIME-25 & 70.0 & 66.7 & 83.3 \\
 & GPQA & 35.9 & 35.4 & 47.0 \\
 & HEval & 98.2 & 99.4 & 100.0 \\
\cmidrule(lr){1-5}
\multirow{3}{*}{DeepSeek V3.2} & AIME-25 & 53.3 & 63.3 & 66.7 \\
 & GPQA & 34.2 & 33.7 & 44.4 \\
 & HEval & 95.1 & 97.0 & 99.4 \\
\bottomrule
\end{tabular}
\end{table}

\section{\texorpdfstring{Decorrelation and Ensemble Gain}{Decorrelation and Ensemble Gain}}
\label{app:causal}

\begin{figure}[ht]
\centering
\includegraphics[width=01.0\linewidth]{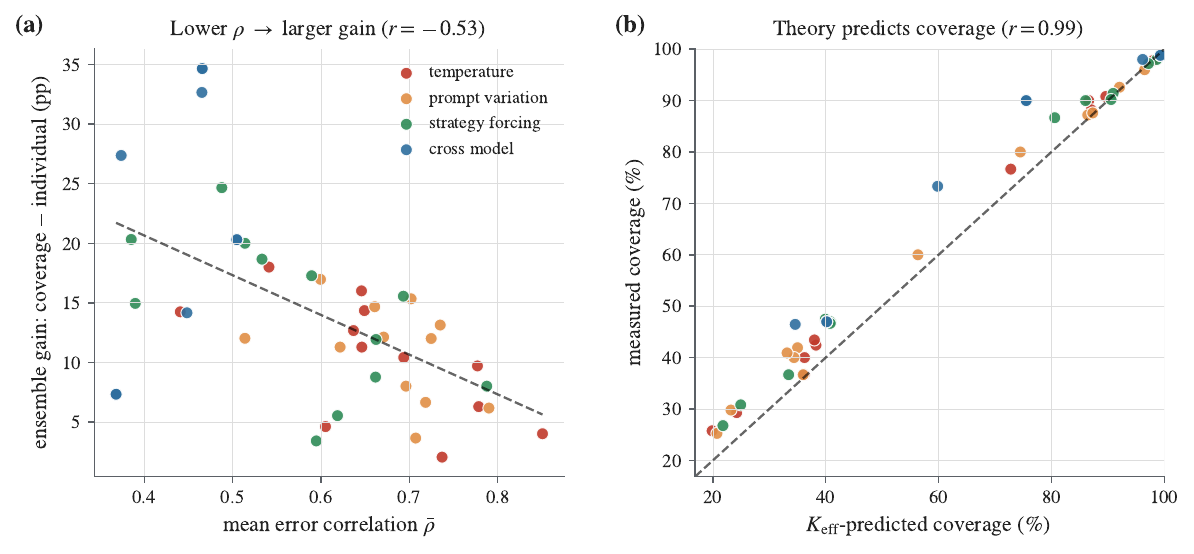}
\caption{\textbf{Decorrelation and ensemble gain.} \textbf{(a)} Ensemble gain vs.\ mean error correlation $\bar\rho$ (each point is a model$\times$benchmark$\times$source cell, and the dashed line is the fit). \textbf{(b)} Descriptive $K_{\mathrm{eff}}$ summary vs.\ measured Coverage@5 (dashed: identity).}
\label{fig:causal}
\end{figure}

Figure~\ref{fig:causal} relates decorrelation to the ensemble gain across all $48$ (model, benchmark, diversity-source) cells of the correlation experiment. \textbf{(a)} The ensemble gain (Coverage@5 minus mean individual accuracy) falls as mean error correlation $\bar\rho$ rises (Pearson $r{=}{-}0.53$, $p{=}10^{-4}$, slope $-0.33$): lower correlation is associated with a larger ensemble benefit across sources and models. \textbf{(b)} The effective ensemble size $K_{\mathrm{eff}}{=}K/(1+(K-1)\bar\rho)$ derived from $\bar\rho$ is strongly associated with the \emph{measured} Coverage@5 ($r{=}0.99$, mean absolute error $4.5$ points). This is an empirical fit across these cells, not a theoretical validation of the approximation.

\section{Strategy Complementarity}
\label{app:complementarity}

\begin{figure}[ht]
\centering
\includegraphics[width=0.75\linewidth]{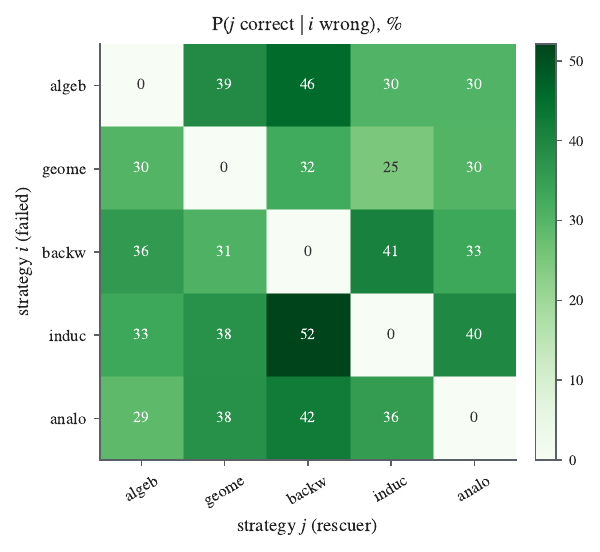}
\caption{\textbf{Strategy complementarity} (Sonnet 4.6, math). $P(j\text{ correct} \mid i\text{ wrong})$: large off-diagonal values show strategies cover each other's distinct failures.}
\label{fig:complementarity}
\end{figure}

Figure~\ref{fig:complementarity} shows the rescue matrix $R_{ij}{=}P(\text{strategy }j\text{ correct}\mid\text{strategy }i\text{ wrong})$ for Claude Sonnet 4.6 on the math benchmarks. Off-diagonal entries of $29$--$52\%$ mean a failed strategy is frequently rescued by another, and the weakest individual strategy (inductive) is among the strongest rescuers, the hallmark of genuine complementarity as opposed to redundancy. This is the ambiguity decomposition made concrete at the strategy level: inductive reasoning errs on a different subset of problems than the analytic strategies, so its weak individual accuracy is offset by how \emph{independently} it fails, the accuracy-for-independence trade the ensemble view rewards. In aggregate, on problems the best single strategy misses, some other strategy succeeds $59\%$ of the time (Sonnet) / $32\%$ (Qwen3-235B), and any-strategy coverage exceeds the best single strategy by $+4.1$ points (math) and $+14.6$ (GPQA).

\section{A Worked Example: Correlated vs.\ Decorrelated Errors}
\label{app:worked}

The mechanism is easiest to see on a single problem. Table~\ref{tab:worked} shows
AIME-2024 II-8 (gold answer $127$) solved by Claude Sonnet 4.6 under two diversity
sources at the same $K{=}5$ budget. Both make two errors, so they are equally
accurate per attempt. What differs is \emph{how} the errors fall. Temperature
sampling draws the same default solution path five times, and its three wrong
attempts collapse onto the \emph{same} incorrect value ($55$), a correlated
failure that outvotes the two correct attempts, so the majority vote returns $55$
and is \emph{wrong}. Strategy-forcing makes two errors as well, but they land on
\emph{different} values ($4$ from the geometric strategy, $55$ from the backward
strategy): the errors do not reinforce one another, the three correct strategies
remain the plurality, and the vote returns $127$ and is \emph{right}. The model,
the budget, and the per-attempt accuracy are identical, so the only difference is
that decorrelated errors fail to form a wrong majority. This is the coverage and
$K_{\mathrm{eff}}$ argument of \S\ref{sec:theory} instantiated on one problem: the
same five votes are worth more when the wrong ones disagree.

\begin{table}[ht]
\caption{\textbf{Correlated vs.\ decorrelated errors on one problem} (Claude Sonnet 4.6, AIME-2024 II-8, gold $127$). Both sources are wrong on two of five attempts. Temperature's errors concentrate on a single wrong value ($55$, in bold), forming a wrong majority, whereas strategy-forcing's errors scatter ($4$, $55$),
so the correct answer keeps the plurality. With equal per-attempt accuracy and opposite vote outcomes, decorrelation alone decides the vote.}
\label{tab:worked}
\centering\small
\begin{tabular}{llcc}
\toprule
Diversity source & Attempt & Answer & Correct \\
\midrule
\multirow{5}{*}{Temperature}
 & $T{=}0.2$ & 127 & \checkmark \\
 & $T{=}0.4$ & \textbf{55} & \\
 & $T{=}0.6$ & 127 & \checkmark \\
 & $T{=}0.8$ & \textbf{55} & \\
 & $T{=}1.0$ & \textbf{55} & \\
\cmidrule(lr){2-4}
 & \emph{Majority vote} & \textbf{55} & \emph{wrong} \\
\midrule
\multirow{5}{*}{Strategy-forcing}
 & algebraic  & 127 & \checkmark \\
 & geometric  & 4   & \\
 & backward   & 55  & \\
 & inductive  & 127 & \checkmark \\
 & analogical & 127 & \checkmark \\
\cmidrule(lr){2-4}
 & \emph{Majority vote} & \textbf{127} & \emph{correct} \\
\bottomrule
\end{tabular}
\end{table}

\section{Structural and Thermal Diversity Compose}
\label{app:hybrid}

Strategy-forcing (structural diversity) and temperature sampling (thermal diversity) are \emph{orthogonal} axes, and they compose. Table~\ref{tab:hybrid} allocates a generation budget as $K$ strategies $\times M$ samples each. Pure thermal scaling saturates (on Sonnet AIME-24, $1$ strategy $\times 10$ samples stays at $86.7$, no better than $\times 5$), whereas adding thermal samples \emph{on top of} the five strategies keeps climbing: $5{\times}1{=}86.7 \to 5{\times}2{=}90.0 \to 5{\times}3{=}96.7$. Structural diversity opens headroom that thermal sampling then fills, and neither alone reaches the combination. This suggests a two-dimensional test-time scaling law: scale strategies first (steeper), then samples within each.

\begin{table}[ht]
\caption{\textbf{Structural $\times$ thermal diversity} ($K$ strategies $\times M$ samples, for $K\!\cdot\!M$ total generations). Thermal samples added on top of strategies keep improving where pure resampling saturates.}
\label{tab:hybrid}
\centering\small
\begin{tabular}{llcc}
\toprule
Allocation & Gens & MATH & AIME-24 \\
\midrule
\multicolumn{4}{l}{\emph{Qwen3-235B}} \\
1 strat $\times$5 & 5 & 93.6 & 36.7 \\
1 strat $\times$10 & 10 & 93.8 & 40.0 \\
5 strat $\times$1 (OMMM) & 5 & 92.6 & 36.7 \\
5 strat $\times$2 & 10 & 93.6 & 40.0 \\
5 strat $\times$3 & 15 & 93.6 & 40.0 \\
\multicolumn{4}{l}{\emph{Sonnet 4.6}} \\
1 strat $\times$5 & 5 & 96.0 & 86.7 \\
1 strat $\times$10 & 10 & 96.2 & 86.7 \\
5 strat $\times$1 (OMMM) & 5 & 95.8 & 86.7 \\
5 strat $\times$2 & 10 & 96.4 & 90.0 \\
5 strat $\times$3 & 15 & 96.6 & 96.7 \\
\bottomrule
\end{tabular}
\end{table}

\paragraph{Scaling on GPQA.}
The crossover on the hard science benchmark (Table~\ref{tab:scaling-gpqa}, Qwen3-235B) is the cleanest illustration of the saturation argument. At small budgets self-consistency leads: with only two attempts, two temperature samples of the model's \emph{default} mode are individually stronger than two of the forced strategies, some of which (e.g.\ a contrived analogy) are weaker in isolation. Thermal sampling, however, saturates almost immediately, since its third, fourth, and fifth samples are near-duplicates of the first, so its accuracy actually drifts down ($27.3\to24.2$), whereas each additional strategy keeps adding a distinct, decorrelated attempt, so OMMM climbs ($22.7\to28.8$) and overtakes by $K{=}5$. This is the same mechanism as the AIME scaling curve (Figure~\ref{fig:scaling_app}), viewed from the other side: where self-consistency's curve flattens, OMMM's is still climbing, because the binding constraint on the ensemble is the diversity of its members, more than their number. The practical implication is a simple allocation rule: spend the first one or two generations on the model's strongest default mode, then spend every further generation on a \emph{new} strategy in place of a repeat sample.

\begin{table}[ht]
\caption{\textbf{Accuracy ($\%$) vs.\ budget $K$ on GPQA} (Qwen3-235B, $198$ problems).
Self-consistency leads at small $K$ but saturates and drifts down as added samples
duplicate the default mode, while OMMM keeps climbing as each new strategy adds a
decorrelated attempt, overtaking by $K{=}5$. \textbf{Bold} marks the better method
at each budget.}
\label{tab:scaling-gpqa}
\centering\small
\begin{tabular}{lccc}
\toprule
Method & $K{=}2$ & $K{=}3$ & $K{=}5$ \\
\midrule
Self-Consistency & \textbf{27.3} & \textbf{25.3} & 24.2 \\
OMMM (ours) & 22.7 & 24.2 & \textbf{28.8} \\
\bottomrule
\end{tabular}
\end{table}

\end{document}